%% file: main.tex
\documentclass[10pt,twocolumn,letterpaper]{article}

\usepackage[pagenumbers]{cvpr} 

\input{preamble}
\definecolor{cvprblue}{rgb}{0.21,0.49,0.74}
\usepackage[pagebackref,breaklinks,colorlinks,allcolors=cvprblue]{hyperref}

\usepackage{multirow}
\usepackage{multicol}
\usepackage{tipa}
\usepackage[table]{xcolor}
\definecolor{color1}{HTML}{00FF00}
\definecolor{color2}{HTML}{33FF00}
\definecolor{color3}{HTML}{66FF00}
\definecolor{color4}{HTML}{99FF00}
\definecolor{color5}{HTML}{CCFF00}
\definecolor{color6}{HTML}{FFCC00}
\definecolor{color7}{HTML}{FF9900}
\definecolor{color8}{HTML}{FF0000}

\usepackage{bm}

\def\confName{CVPR}
\def\confYear{2027}

\title{SLAM3R-V2: Globally Consistent Dense SLAM from Monocular RGB Videos}

\author{
Yuzheng Liu$^{1}$\thanks{
Joint first author} \quad
Siyan Dong$^{2}$\footnotemark[1] 
 \footnotemark[2] \quad
Jincheng Han$^{1}$ \quad
Yi Ma$^{2}$ \quad
Yanchao Yang$^{2}$ \quad
Baoquan Chen$^{1}$\thanks{Corresponding author} \\
$^1${Peking University} \quad
$^2${The University of Hong Kong} 
}

\begin{document}
\maketitle

\begin{figure*}[!tbh]
\centering
\includegraphics[width=0.99\linewidth]{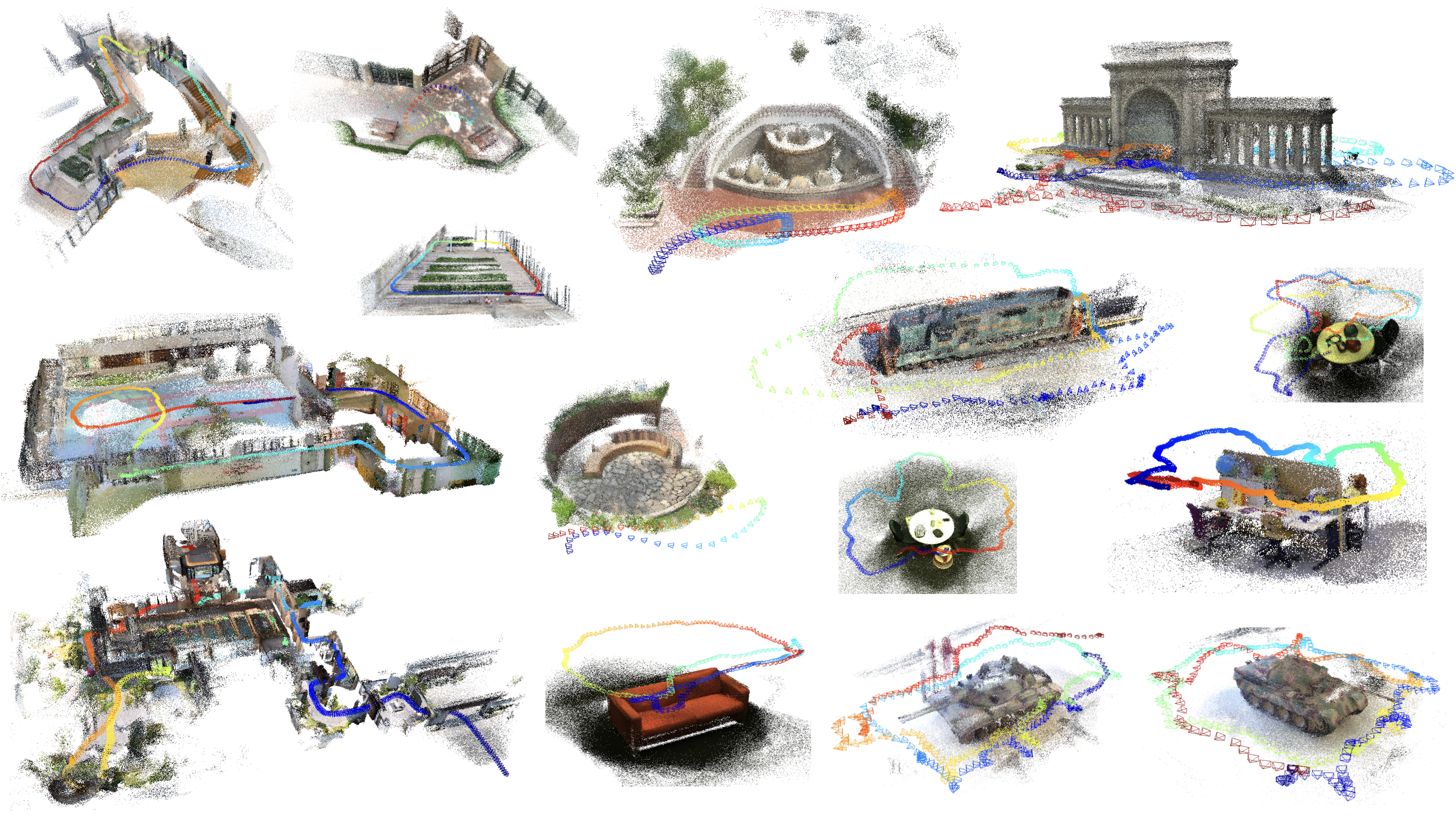}
\caption{
3D reconstruction results of the proposed SLAM3R-V2 system.
Our system achieves accurate camera tracking and globally consistent dense scene reconstruction from monocular RGB videos across diverse scenes and scales. The video sequences are sampled from public datasets, internet footage, and self-captured sequences. 
The camera frustums are subsampled for better visualization, and the color gradient from blue to red indicates the camera trajectory.
}
\label{fig:teaser}
\end{figure*}

\input{sec/0_abstract}    
\input{sec/1_intro}

\begin{figure*}[th]
\centering
\includegraphics[width=0.99\linewidth]{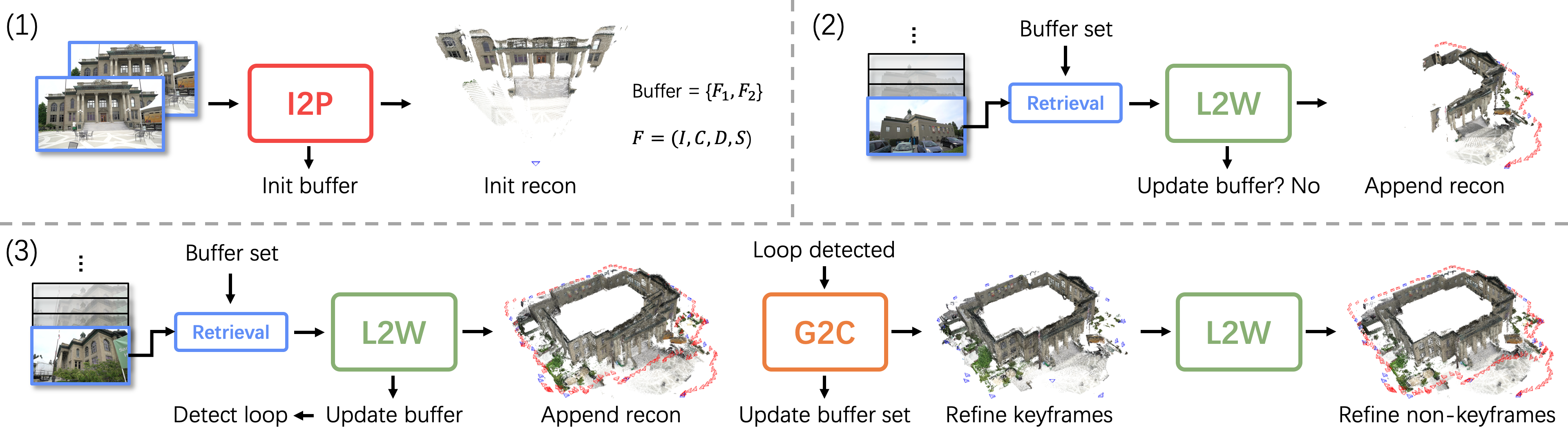}
\caption{
SLAM3R-V2 Overview. 
(1) Initialization: The system feeds the first few images into the Image-to-Points (I2P) module for camera and depth initialization. It maintains a buffer of keyframe reconstructions, which serve as anchors for the following incremental reconstruction and global refinement.
(2) Incremental reconstruction: Each following frame is passed through a lightweight retrieval module to select suitable keyframes as anchors. The Local-to-World (L2W) module then reconstructs the frame's camera and depth, aligned to the anchors. The buffer is updated if the new frame is selected as a keyframe.
(3) Global refinement: Once the buffer is updated, the system detects loop closures. If a loop is detected, keyframes within the loop are jointly refined using the Global-to-Closure (G2C) module to correct potential drift. Non-keyframes in the loop can be re-aligned by L2W with their neighboring keyframes as anchors.
}
\label{fig:pipeline}
\end{figure*}

\input{sec/2_related}

\input{sec/3_method}

\input{sec/4_exp}

\input{sec/5_conclusion}

\input{sec/6_statement}

\input{sec/X_supp}

{
    \small
    \bibliographystyle{ieeenat_fullname}
    \bibliography{main}
}


\end{document}

%% file: sec/0_abstract.tex
\begin{abstract}

While feed-forward dense SLAM systems excel at local reconstruction, they can suffer from accumulated drift over extended trajectories due to the lack of global loop closure. To address this, we introduce SLAM3R-V2, an upgraded version of SLAM3R that achieves globally consistent dense SLAM from monocular RGB videos in a purely feed-forward manner. Our core contribution is a Global-to-Closure (G2C) module, which corrects potential drift upon revisiting through a hierarchical refinement mechanism that balances global geometric consistency with computational efficiency. Alongside G2C, SLAM3R-V2 incorporates minimal yet necessary upgrades to SLAM3R's Image-to-Points (I2P) and Local-to-World (L2W) modules to support fast anchor initialization as well as online tracking and mapping. Implemented on a unified transformer backbone with module-specific adaptations, the entire pipeline seamlessly couples local reconstruction with global refinement. Experiments across diverse datasets show that SLAM3R-V2 outperforms existing dense SLAM methods in both camera tracking accuracy and scene reconstruction quality. 
Code: 
\small{\url{https://github.com/PKU-VCL-3DV/SLAM3R-V2}.} 

\end{abstract}

%% file: sec/1_intro.tex
\section{Introduction}

Dense SLAM (Simultaneous Localization and Mapping) plays a pivotal role in computer vision, graphics, and robotics. From a stream of RGB frames, it recovers per-frame camera motion as well as the dense 3D geometry of the captured scene. This capability serves as a fundamental building block for a wide range of applications, such as augmented reality (AR) and robot navigation.

Classical SLAM pipelines typically couple sparse reconstruction and camera tracking in an integrated system~\cite{klein2007parallel,davison2007monoslam,mur2015orb}, and rely on the estimated camera parameters as constraints for dense reconstruction~\cite{furukawa2015multi,schonberger2016pixelwise,yao2018mvsnet}.
Coupled dense SLAM systems~\cite{newcombe2010live,newcombe2011dtam,teed2021droid} often incorporate priors from optical flow~\cite{teed2020raft}, depth~\cite{teed2021droid}, multi-view stereo~\cite{koestler2022tandem,wang2024learning}, and radiance fields~\cite{zhang2023go,zhu2024nicer}, among others.

Since the rise of geometric foundation models~\cite{wang2024dust3r,wang2025vggt,wang2025pi,wang2026vggtomega,depthanything3}, dense SLAM has undergone a paradigm shift. Leveraging large-scale training on diverse datasets, these models can directly infer camera parameters and scene points from multi-view images.
They are now widely integrated into streaming 3D reconstruction~\cite{wang20243d,wang2025continuous,chen2025long3r,chen2026geometric}.
Nevertheless, existing foundation model-based incremental reconstruction still fails to ensure global consistency over long sequences, as drift accumulates over time.
Integrated SLAM systems~\cite{murai2025mast3r,maggio2025vggt,maggio2026vggt} apply post-optimization for global alignment, while SLAM3R~\cite{liu2025slam3r} remains purely feed-forward and mitigates drift by retrieving multiple historical frames as anchors.
However, SLAM3R still lacks a mechanism to refine historical frames for error correction. Moreover, it relies on external solvers to compute camera parameters after scene reconstruction.

To address these limitations, we introduce SLAM3R-V2, an upgraded version of SLAM3R that unifies camera tracking, scene reconstruction, and loop closure within a purely feed-forward framework, without test-time post-optimization or external solvers. 
Specifically, SLAM3R-V2 processes an input video stream with three core components: (1) an Image-to-Points (I2P) module that consumes the first few frames for initial 3D reconstruction and establishes scene anchors; (2) a Local-to-World (L2W) module that performs incremental camera tracking and scene reconstruction aligned with the anchors; and (3) a Global-to-Closure (G2C) module that is triggered for global refinement upon loop detection. 
{
In addition, a lightweight retrieval module supplies historical frames as anchors for L2W and as loop-detection candidates for G2C. 
}
The I2P, L2W, and G2C modules are built upon transformer-based networks with a shared geometric foundation model as the backbone and lightweight LoRA adaptations. In particular, I2P uses a frozen backbone to infer camera parameters and depth maps for initialization, while L2W and G2C condition their decoders on the anchors' camera and depth embeddings for incremental tracking, scene reconstruction, and global refinement, respectively.

We summarize our contributions as follows:

\begin{itemize}

\item \textbf{G2C and hierarchical global refinement.} We introduce the Global-to-Closure (G2C) module, our core contribution, which is triggered upon loop closure: it first refines a set of keyframes and then refines the non-keyframes by re-executing L2W, achieving two-level hierarchical error correction at controlled computational overhead.

\item \textbf{I2P and L2W upgrades.} We further upgrade the Image-to-Points (I2P) and Local-to-World (L2W) networks by building them, together with G2C, on a shared geometric foundation model with minimal yet necessary adaptations, enabling flexible input and output of camera poses and depth maps for incremental tracking and mapping.

\item \textbf{A dense SLAM system with improved tracking and reconstruction performance.} We conduct extensive experiments on public datasets covering both indoor and outdoor scenes. The proposed SLAM3R-V2 system demonstrates superior performance in camera tracking and scene reconstruction both numerically and visually, while maintaining online operation on a consumer-grade GPU.
\end{itemize}

%% file: sec/2_related.tex
\section{Related Work}

\subsection{Traditional Dense SLAM}
Early works on live dense reconstruction~\cite{newcombe2010live,stuhmer2010real,newcombe2011dtam} are built upon mathematical foundations and optimization formulations, but they typically rely on restrictive assumptions and can fail in challenging scenarios such as low-texture regions and illumination variations. 
Over the past years, this field has witnessed rapid advancement with the proliferation of deep neural networks. 
Before the rise of geometric foundation models, dense SLAM was primarily dominated by two approaches: rendering-based per-scene optimization techniques~\cite{zhu2024nicer,matsuki2024gaussian}, and depth estimation with pre-trained networks~\cite{teed2021droid,koestler2022tandem}.
The former adopts neural fields~\cite{mildenhall2021nerf} or Gaussians~\cite{kerbl3Dgaussians} as scene representations, which prioritize photorealistic rendering that can compromise geometric reconstruction. 
The latter generally emphasizes tracking accuracy, yet its reconstructed scene often contains geometrically inconsistent points across views.

Our system adopts a decoupled design for camera parameters and depth maps, with supervision applied to both. Scene points are then recovered from the predicted camera and depth. Following SLAM3R~\cite{liu2025slam3r} and other geometric foundation models, we also supervise scene points to enforce cross-view consistency.

\subsection{Dense Reconstruction with Foundation Models}
\label{sec:foundation}

Geometric foundation models~\cite{wang2024dust3r,dens3r,wang2025vggt,wang2025pi} predict scene points directly from multi-view images. The pointmap representation originates from scene coordinate regression, originally proposed for camera relocalization~\cite{brachmann2017dsac,brachmann2018learning,jiang2025r}. Although recent works pre-train and then adapt to new scenes~\cite{dong2022visual,brachmann2023accelerated,brachmann2024scene}, these schemes essentially overfit to scene-specific coordinate systems, limiting their generalization.

DUSt3R~\cite{wang2024dust3r} introduces two-view pointmap prediction in a normalized relative coordinate system, marking a pivotal step toward generalization. It adopts Vision Transformers~\cite{dosovitskiy2020image} as its backbone and leverages large-scale training on mixed datasets, establishing one of the earliest geometric foundation models.
Following DUSt3R, streaming-based approaches employ incremental strategies for sequential 3D reconstruction~\cite{wang20243d,wang2025continuous,chen2025long3r,wu2025point3r,chen2025ttt3r,lan2025stream3r,zhuo2025streaming,chen2026geometric}; however, their primary bottleneck lies in accumulated drift over time. 
In contrast, batched multi-view models adopt global attention mechanisms to enable multi-view 3D reconstruction in a single forward pass~\cite{elflein2025light3r,duisterhof2025mast3r,yang2025fast3r,wang2025vggt,wang2025pi,shen2025fastvggt,peng2026omnivggt}, but they incur waiting latency for new frames and suffer from computational overhead and redundancy.
Our approach combines streaming reconstruction with batched refinement, enabling both instant reconstruction and global consistency. Global refinement is hierarchical and is triggered only upon loop closure. This design balances reconstruction quality and computational efficiency.

Foundation models are increasingly integrated with SLAM systems~\cite{leroy2024grounding,liu2025slam3r,murai2025mast3r,maggio2025vggt}. 
Most recent works~\cite{maggio2026vggt,chen2026geometric,yuan2025slam,wang2026amb3r} also attempt to combine incremental and global reconstruction strategies. However, they suffer from either a lack of drift correction, reliance on iterative optimization, or high computational overhead. In contrast, our purely feed-forward SLAM system runs on consumer-grade GPUs.

%% file: sec/3_method.tex
\section{Method}

\begin{figure*}[!t]
\centering
\includegraphics[width=0.99\linewidth]{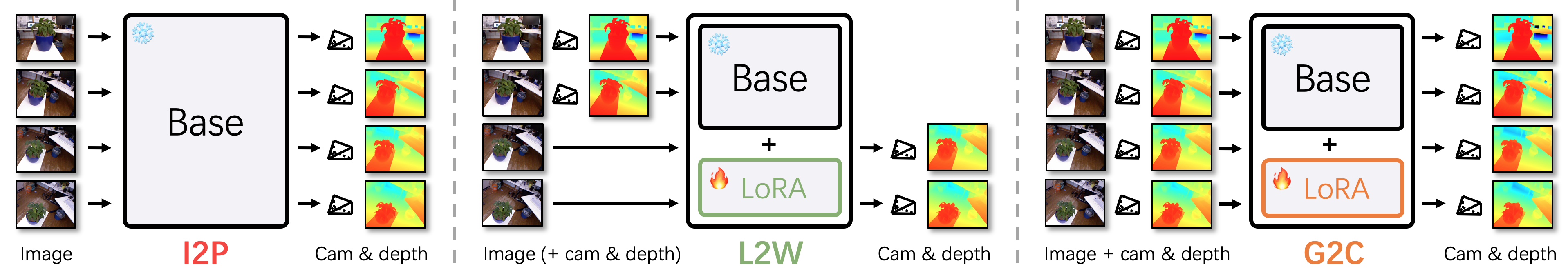}
\caption{
Key network models of SLAM3R-V2. 
The Image-to-Points (I2P), Local-to-World (L2W), and Global-to-Closure (G2C) modules are all implemented with feed-forward neural networks. They share the same geometric foundation model as the backbone, with module-specific adaptations.
Left: The I2P model is a frozen backbone, which takes only images as input and infers camera parameters and depth maps.
Middle: The L2W model takes a partial reconstruction as additional input and is trained to reconstruct new frames against the fixed partial reconstruction.
Right: The G2C model takes previous reconstructions as input and is trained to jointly refine all predictions. 
}
\label{fig:network}
\end{figure*}

\paragraph{Problem Statement}
The input is a monocular video consisting of consecutive RGB image frames 
$\{I_i \in \mathbb{R}^{H \times W \times 3}\}_{i=1}^{N}$,
which capture a static scene from a moving camera. 
We assume the images are undistorted, and our goal is to reconstruct both the camera parameters and the dense scene geometry. 
For camera parameterization, we adopt a pinhole model with a centered principal point and estimate the focal lengths $f_x$ and $f_y$ in the camera intrinsics, together with the 6-DoF camera pose
$P = [\mathbf{R} \mid \mathbf{t}]$
of each image, where $\mathbf{R} \in \mathrm{SO}(3)$ denotes the rotation matrix and $\mathbf{t} \in \mathbb{R}^3$ the translation vector.
For scene geometry, we estimate a depth map
$D \in \mathbb{R}^{H \times W}$
for each image and unproject it into 3D points using estimated camera parameters.

\paragraph{System Overview}
At inference time, our system classifies the input images into keyframes and non-keyframes. Keyframes serve as anchors for scene initialization, incremental reconstruction, and global refinement.

As illustrated in Figure~\ref{fig:pipeline}, our pipeline begins with the Image-to-Points (I2P) module, which takes the first few frames as input and produces an initial 3D reconstruction consisting of camera parameters and depth maps. These frames are all treated as keyframes and stored in a buffer set that serves as working memory. For each subsequent frame, it is first used as a query to retrieve suitable keyframes as anchors. The Local-to-World (L2W) module then takes the query frame and the retrieved anchors as input and outputs a reconstruction (camera and depth) of the query frame aligned with the anchors. If the newly registered frame meets the predefined criteria, it is considered a keyframe and inserted into the buffer set. 
Once the buffer set is updated, the system uses predefined criteria to check whether a loop closure (i.e., a revisit) has occurred. If so, it triggers the Global-to-Closure (G2C) module, which takes the keyframes in the loop as input and outputs refined reconstructions for them to correct accumulated drift. The non-keyframes in the loop are then refined by re-executing L2W with their adjacent keyframes as anchors. 

The I2P, L2W, and G2C modules are all implemented as feed-forward neural networks. In the following, we first introduce the network designs and their training paradigms in Section~\ref{subsec:networks}. We then elaborate on the SLAM3R-V2 system at inference time in Section~\ref{subsec:system}.

\subsection{Network Models}
\label{subsec:networks}

As illustrated in Figure~\ref{fig:network}, the Image-to-Points (I2P), Local-to-World (L2W), and Global-to-Closure (G2C) networks are all built on the same geometric foundation model as a backbone, with module-specific adaptations. By default, we use DA3~\cite{depthanything3} as this base model, and for retrieval we employ SALAD~\cite{izquierdo2024optimal} with DINOv2~\cite{oquab2023dinov2}.

\paragraph{Input and Output.}
The networks can take as input images $\{I\}$, camera parameters $\{C=(f_x, f_y, \mathbf{R}, \mathbf{t})\}$, and depth maps $\{D\}$. The outputs are camera parameters $\{C\}$ and depth maps $\{D\}$ together with confidence scores $\{S \in \mathbb{R}^{H \times W}\}$, which are used to prune uncertain depths.

The image and camera embeddings remain the same as in the base model. Each frame is represented by a set of image patch tokens, appended with a camera token: the camera token is used to read out the camera parameters, while the patch tokens are used for depth estimation.
We threshold the predicted confidence to mark low-confidence pixels as invalid. For a depth map used as input, it is first concatenated channel-wise with the resulting mask and then embedded similarly to the image input.

\paragraph{I2P Network}
The goal of the I2P network is to infer camera parameters and scene points from RGB images alone. Concretely, we employ an off-the-shelf geometric foundation model and keep it frozen. This model can be regarded as an encoder with intra-frame attention, followed by a decoder that alternates between intra- and inter-frame attention. 
The camera tokens are of two types: one for the anchor view (i.e., the identity pose), and the others for the remaining views. The I2P network takes $\{I\}$ as input and outputs the corresponding reconstructions $\{(C, D, S)\}$.

\paragraph{L2W Network}
The goal of the L2W network is to reconstruct new frames with respect to a given partial reconstruction. We build the L2W network on top of the I2P network and condition it on additional input camera and depth. Specifically, the camera and depth embeddings are injected into the frame tokens in the decoder: the camera embeddings replace the camera tokens, and the depth embeddings are added to the patch tokens. To adapt the pre-trained model to this setting, we introduce a small number of learnable parameters via LoRA~\cite{hu2021lora} in the decoder. 

The L2W network takes two branches of input: $\{(I,C,D,S)\}_{\mathrm{anc}}$ represents the given reconstructions, and $\{I\}_{\mathrm{qry}}$ represents the images to be reconstructed. The inter-frame attentions are set to be unidirectional from anchor to query, and the L2W network is trained to maintain an identical mapping for the anchor while reconstructing the query in the anchor's coordinate system.

\paragraph{G2C Network}
The goal of the G2C network is to refine existing reconstructions. It is also built on top of the I2P network and conditioned on the input camera and depth. 
The camera and depth embeddings are injected into the decoder as in L2W, using another set of LoRA~\cite{hu2021lora} parameters.
The G2C network takes a set of reconstructions $\{(I,C,D,S)\}$ as input and outputs refined reconstructions.

\paragraph{Cascaded Training}
The L2W and G2C networks are trained in a cascaded manner with the same set of training samples, consisting of short video clips from a mixture of public datasets: 
Aria Synthetic Environments~\cite{avetisyan2024scenescript}, 
Co3D V2~\cite{reizenstein2021common},
MapFree~\cite{arnold2022mapfree}, 
Replica~\cite{straub2019replica}, 
ScanNet V2~\cite{dai2017scannet}, 
ScanNet++ V2~\cite{yeshwanth2023scannet++}, 
and
TartanAir~\cite{wang2020tartanair}.
For each clip, half of the images are fed into I2P for initial reconstruction and serve as anchors for L2W and G2C. The anchors and the remaining images are then fed into L2W for incremental reconstruction. The resulting reconstructions are fed into G2C for refinement.
We apply canonicalization: one frame is set to the identity pose, and the translations of the camera poses and the depth maps are jointly normalized to unit scale before embedding. The original scale can then be recovered by applying the inverse of this normalization to the predictions.
We apply supervision to both the L2W and G2C outputs. Following the literature~\cite{depthanything3,wang2026vggtomega}, we use a commonly adopted combination of L1 supervision signals, including camera, depth, and point losses:
\begin{equation*}
\mathcal{L} = \lambda_{cam}\mathcal{L}_{cam} + \lambda_{dep}\mathcal{L}_{dep} + \lambda_{pts}\mathcal{L}_{pts}.
\end{equation*}
Please refer to the supplementary material for details.

\paragraph{Discussion}
Compared with SLAM3R, which employs separate I2P and L2W models, SLAM3R-V2 uses a shared backbone with minimal yet necessary module-specific adaptations for L2W and the newly introduced G2C module. Unlike a point-only head, it supports decoupled prediction of camera parameters and depth maps. Moreover, cascaded training enables L2W and G2C to be trained on actual reconstructions as input, rather than relying on manually added noise and perturbations for data augmentation.

\subsection{SLAM System}
\label{subsec:system}

\paragraph{Initialization}
The SLAM pipeline starts with the I2P module, which takes the first few input frames and initializes the 3D reconstruction. It fixes the gauge freedom by treating one view (the first view by default) as the identity pose, and it establishes a fixed scene scale for the subsequent reconstruction. By default, I2P takes the first two frames as input. 
They are treated as keyframes and form the initial buffer set, which serves as working memory (anchors) to facilitate the following reconstruction process.

\paragraph{Working Memory and Retrieval}
After initialization, the keyframes are fed into the retrieval network to extract retrieval features, which are stored in the buffer set together with the corresponding keyframe reconstructions. Subsequent frames in the stream are then passed through the retrieval network to select suitable keyframes as anchors before being reconstructed by the L2W module. The buffer set has a maximum capacity of $L$ frames; when it is full, we use reservoir sampling~\cite{liu2025slam3r} to remove one existing keyframe.

\paragraph{Incremental Reconstruction}
The streaming reconstruction with the L2W module takes each incoming frame and performs relative reconstruction with respect to its retrieved anchors. As in training, the input is canonicalized: the camera poses are first transformed into the coordinate frame of one view (by default, the earliest keyframe, which is set as the identity pose), and the camera translations and depth maps are jointly normalized to unit scale. 
The predictions from the L2W network are then inverse-transformed back to the original coordinate system and scale.

While L2W supports multi-query co-reconstruction, there is a trade-off between frame waiting latency and network forward latency: one can either batch a few subsequent images and reconstruct them in parallel, or reconstruct frames one by one. Since consecutive frames usually retrieve similar keyframes, we let the first incoming frame retrieve at most $K$ keyframes and wait for the following at most $B$ images to form a batch.

After each L2W run, the newly reconstructed frames are examined in order to determine whether they qualify as new keyframes, by comparing their relative pose to the last keyframe against thresholds $\tau_r$ and $\tau_t$ for rotation and translation, respectively. If either threshold is exceeded, the frame is inserted into the buffer set as a new keyframe.

\begin{figure}[!tb]
\centering
\includegraphics[width=0.99\linewidth]{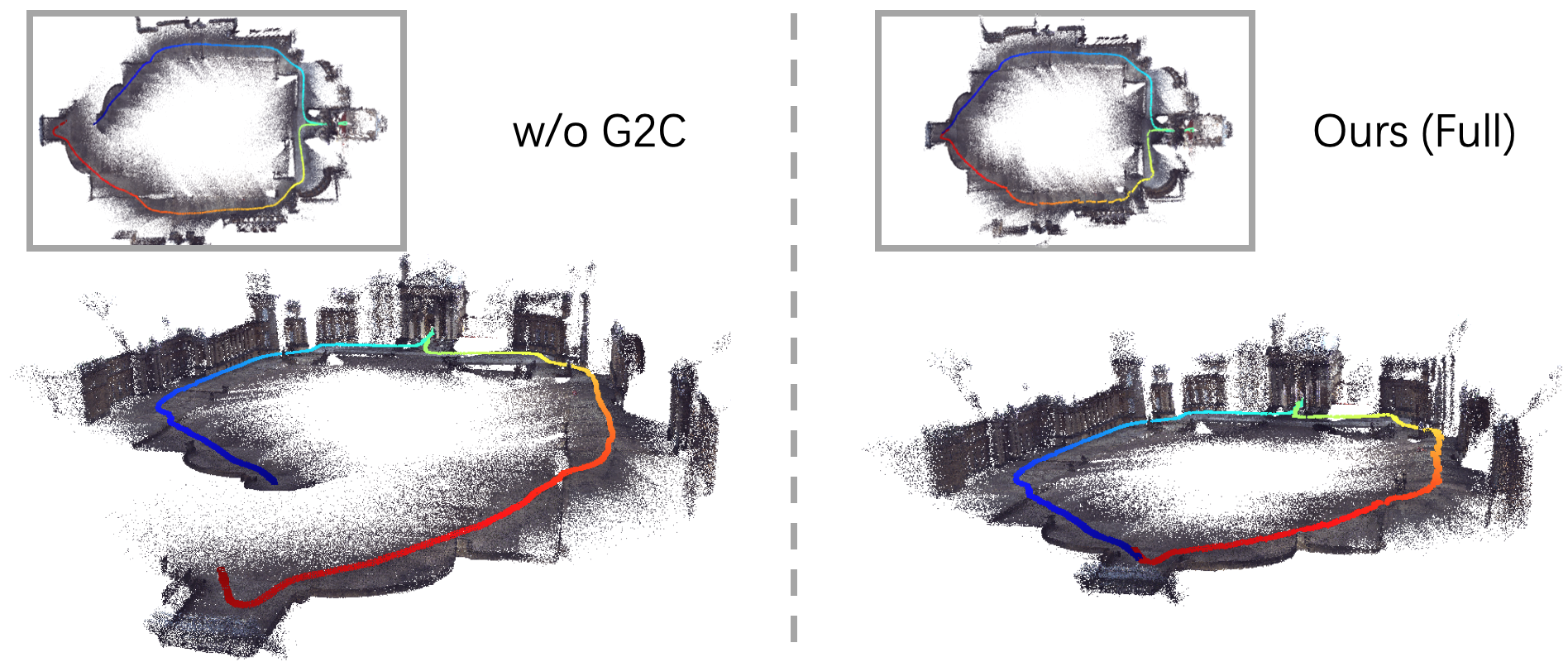}
\caption{
We visualize the necessity of global refinement for correcting accumulated drift. While I2P and L2W achieve smooth camera tracking and scene reconstruction, errors inevitably accumulate over many frames, resulting in misalignment along long trajectories. With the G2C module, our system effectively achieves globally consistent reconstruction.
}
\label{fig:abl_g2c}
\end{figure}

\paragraph{Loop Detection and Global Refinement}
The system detects loops after the buffer set update. 
If the newly inserted keyframe $i$ and its earliest retrieved keyframe $j$ are separated by more than $\tau_g$ keyframes, we treat the pair as a potential revisit.
We then verify the overlap between $i$ and $j$ by passing only the two frames through L2W and projecting the points of one frame into the other view using the camera and depth predictions. 
If the overlapping pixel ratio exceeds $\tau_o$, the revisit is confirmed, and all keyframes between $i$ and $j$ are collected for G2C refinement.
To control the execution frequency, we set a cooldown threshold of $\tau_c$ keyframes during which G2C is not triggered.

Similar to L2W, the G2C module operates in the relative coordinate system, as in training. 
The camera poses and depth maps are canonicalized before embedding. The predictions are then transformed back to the scene map using the earliest keyframe as the reference.

The system performs global refinement in a two-level hierarchy: G2C first refines the keyframes, and the non-keyframes in the loop are then refined by re-executing L2W with neighboring keyframes as anchors.
Since only keyframes serve as anchors, the second-level refinement is independent of the following streaming reconstruction and can thus be performed asynchronously, e.g., after the entire video has been reconstructed.

\paragraph{Discussion}
At the system level, SLAM3R-V2 brings further improvements over SLAM3R. First, a small batching window balances frame waiting latency and network forward latency, enabling online initialization, tracking, and mapping. Second, loop closure with hierarchical refinement corrects accumulated drift and improves global consistency at controlled computational overhead.

%% file: sec/4_exp.tex
\begin{figure*}[!tbh]
\centering
\includegraphics[width=0.99\linewidth]{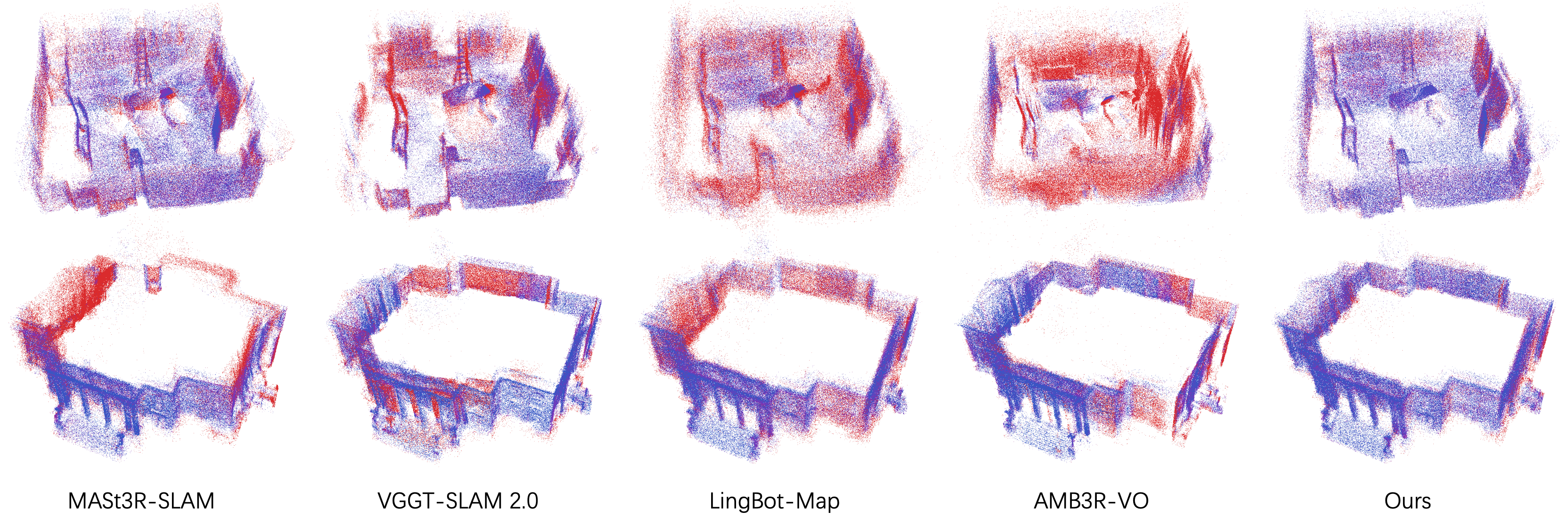}
\caption{
Reconstruction accuracy visualization on EuRoC and T\&T. Points are subsampled for better visualization. The color gradient from blue to red indicates increasing error. Our results are predominantly blue, indicating better reconstruction accuracy.
}
\label{fig:compare}
\end{figure*}

\input{tab/main_pose}
\input{tab/main_recon}

\section{Experiments}

\input{tab/cam_spire}

\input{tab/abl_module}
\input{tab/abl_g2c}

\paragraph{System Parameters}
By default, we use a unified parameter setting for our SLAM system.
Images are resized to a width of 504 pixels.  
I2P initialization uses the first two frames, 
and depth pixels with confidence $S < 1.5$ are masked as invalid.
The buffer capacity is $L = 200$ frames,
and we retrieve at most $K = 5$ frames as anchors. We wait for at most $B=5$ consecutive frames to form a batch for co-construction. 
The keyframe selection threshold for relative rotation is $\tau_r = 20^{\circ}$. Since translation thresholds depend on scene scale, we set $\tau_t$ to 0.2 of the mean valid depth of the last keyframe.
The G2C parameters are $\tau_g = 10$, $\tau_o = 30\%$, and $\tau_c = 5$. For L2W and G2C inference, we select the earliest keyframe as the reference view (i.e., identity pose). 
In Section~\ref{sec:analysis}, we perform ablation studies and parameter analysis.

\paragraph{Test Datasets}
Our evaluation is conducted on public datasets: 7-Scenes~\cite{shotton2013scene}, TUM RGB-D~\cite{sturm12iros}, EuRoC~\cite{Burri25012016}, and Tanks \& Temples~\cite{knapitsch2017tanks}.
7-Scenes and TUM are widely used benchmarks in the literature, comprising diverse indoor scenes. 
EuRoC consists of longer indoor sequences with larger spatial extents (up to 130\,m), captured as grayscale imagery under challenging drone motion. 
Tanks \& Temples features larger and more complex scenarios spanning both indoor and outdoor settings.
We also compare our method with representative competitors on Oxford Spires~\cite{tao2025spires}, which contains mixed indoor-outdoor sequences spanning 5-7 K frames and covering about 250-400 m of walking.
To further evaluate generalization capability, we also test our system on diverse video sources from other datasets, internet footage, and self-captured sequences.

\paragraph{Evaluation Metrics}
Camera poses are evaluated using absolute trajectory error (ATE), computed as the root mean square error (RMSE). 
Scene geometry is evaluated using accuracy and completeness, measured as the Chamfer distance from the reconstructed scene points to the ground truth for accuracy and vice versa for completeness.
Note that the reconstructions are not in metric scale, so we align them to the ground truth before computing the metrics.

\begin{figure*}[!t]
\centering
\includegraphics[width=0.99\linewidth]{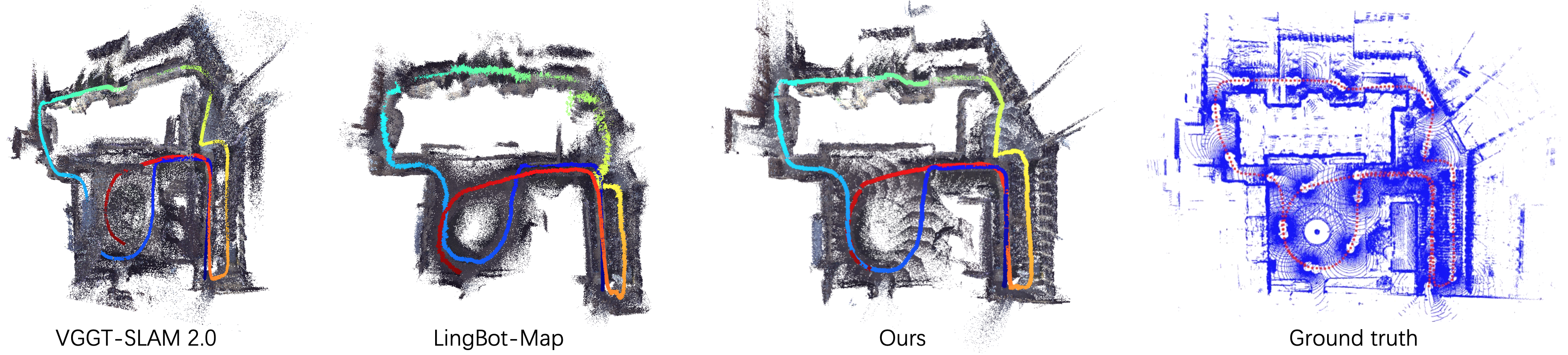}
\caption{
Visual comparison on Oxford Spires.
VGGT-SLAM 2.0 leverages SL(4) optimization, which can introduce distortions. LingBot-Map suffers from accumulated drift. Our reconstruction aligns well with the ground truth, demonstrating the effectiveness of our method.
}
\label{fig:spires}
\end{figure*}

\input{tab/time}

\subsection{Comparison}
\label{sec:comparison}

We compare our method with a collection of published and open-source SLAM works built on geometric foundation models, including
Spann3R~\cite{wang20243d}, TTT3R~\cite{chen2025ttt3r}, Stream3R~\cite{lan2025stream3r}, MASt3R-SLAM~\cite{murai2025mast3r}, 
VGGT-SLAM 2.0~\cite{maggio2026vggt}, 
LingBot-Map~\cite{chen2026geometric}, 
AMB3R-VO~\cite{wang2026amb3r},
and the original SLAM3R~\cite{liu2025slam3r}. 
These methods cover both pure feed-forward and combined optimization approaches.
For reference, we also list the performance of several offline methods that require the entire sequence as input: 
Scal3R~\cite{xie2026scal3rscalabletesttimetraining}, SAIL-Recon~\cite{deng2025sail}, and VGGT-Long~\cite{deng2025vggtlongchunkitloop}. 
The experiments in this section are conducted on an NVIDIA L40 GPU. 
Results for methods excluded due to computational limits or long-sequence sampling are provided in the supplementary.

\paragraph{Camera Tracking}
The results are reported in Table~\ref{tab:main_pose}.
Errors are computed over all frames after running each full input sequence, and each predicted trajectory is aligned to the ground truth and evaluated in metric scale (cm).
EuRoC and T\&T are more challenging than 7-Scenes and TUM: as sequences become longer or scenes become larger, errors rise accordingly.
Several purely streaming methods such as Spann3R, TTT3R, and Stream3R produce significant drift and are therefore excluded from the comparison. The original SLAM3R also exhibits large pose errors.
Our system maintains moderately low error and consistently achieves the best results among both online and offline competitors.

\paragraph{Scene Reconstruction}
Dense scene reconstruction can be harder than camera estimation, and there is a trade-off between reconstruction accuracy and completeness. The results are reported in Table~\ref{tab:main_recon}.
While LingBot-Map and AMB3R-VO leverage strong geometric foundation models, they suffer from accumulated drift, as shown in Figure~\ref{fig:compare}.
MASt3R-SLAM and VGGT-SLAM 2.0 apply conventional optimization on top of network predictions, yet still produce erroneous results due to imperfect initial predictions, since they typically optimize poses or deform scene points rather than re-estimating or correcting them. 
Our system achieves the lowest errors among online methods on both metrics. With previous reconstructions injected as conditions, our reconstruction is more stable; with hierarchical refinement, the camera and depth can be rectified by the networks.

\paragraph{Larger-Scale Scenes} 
On larger scenes with longer sequences, most competing methods fail; e.g., SLAM3R largely fails on this dataset after about 1K frames.
We compare with representative methods in Table~\ref{tab:oxford_ate} and Figure~\ref{fig:spires}, demonstrating our superior performance.

\subsection{Analysis}
\label{sec:analysis}

\paragraph{Ablation on Backbone} 
We evaluate two versions of our network modules: by default, we use DA3-GIANT~\cite{depthanything3} as the backbone, and alternatively, we use VGGT-$\Omega$-1B~\cite{wang2026vggtomega}. Reconstruction results are reported in Tables~\ref{tab:main_pose} and~\ref{tab:main_recon}. 
Both versions outperform competing methods, 
demonstrating that the effectiveness of our approach goes beyond the strong performance of the base models.

\paragraph{Ablation on Pipeline Modules}
Since I2P is a base model and not ablatable, we mainly verify the effectiveness of our L2W and G2C modules, as well as the retrieval network we employ. As shown in Table~\ref{tab:pipeline_ablation}, to verify the effectiveness of L2W and G2C with reconstruction injection, we replace them with the I2P network and observe degraded pose errors, indicating the effectiveness of our L2W and G2C design. We also try removing the G2C module, which results in significantly larger pose errors, especially in large scenes such as EuRoC-MH01, and Spires-ble\_05 (Figure~\ref{fig:abl_g2c}). Replacing the retrieval network with classical Bag-of-Words (with ORB)~\cite{mur2015orb} is also less effective than our default choice with SALAD~\cite{izquierdo2024optimal}.

\paragraph{Impact of G2C Parameters}
We analyze the impact of the G2C trigger thresholds in Table~\ref{tab:g2c_ablation}. Our default setting (10/30\%/5) achieves the lowest pose errors overall, and the parameters can be tuned per scene to achieve better results. The slight differences indicate the effectiveness and robustness of our method. However, lowering $\tau_{o}$ to a threshold such as 20\% results in loop detection on low-overlap image pairs, which can increase pose errors.

\paragraph{Runtime Statistics}
In Table~\ref{tab:runtime_breakdown}, we report the runtime breakdown of our SLAM system on four sampled scenes from different datasets. The system supports online inference on a consumer-grade GPU (NVIDIA RTX 4090 D).

\paragraph{Generalization}
In Figure~\ref{fig:teaser}, we visualize more reconstruction results from diverse data sources, demonstrating our reliable performance across different scenes and scales.

%% file: tab/main_pose.tex
\begin{table}[!t]
\centering
\caption{
Camera pose accuracy measured by trajectory error (cm). The best results for each method category are highlighted in bold. The underlined numbers indicate that our method
achieves the best performance among all competitors. 
*: Only five scenes are used due to imperfect ground-truth trajectories.
\dag: evaluated with subsampled input frames on 7-Scenes.
}
\label{tab:main_pose}

\resizebox{0.91\linewidth}{!}{

\begin{tabular}{l|l|c|c|c|c}

\toprule

& \multirow{1}{*}{Method} & \multirow{1}{*}{7-Scenes} & \multirow{1}{*}{TUM} & \multirow{1}{*}{EuRoC} & \multirow{1}{*}{T \& T *} \\

\midrule

\multirow{3}{*}{\rotatebox{90}{Offline}} 

& Scal3R & 8.18 & 9.11 & \textbf{42.40} & \textbf{19.17} \\
& SAIL-Recon & \textbf{3.42} & \textbf{5.13} & 55.93 & 22.04 \\
& VGGT-Long & 8.20 & 8.24 & 43.93 & 21.00 \\

\midrule

\multirow{10}{*}{\rotatebox{90}{Online}}

& Spann3R$^{\dag}$ & 11.42 & 30.51 & 304.60 & -- \\
& TTT3R$^{\dag}$ & 8.28 & 30.57 & 230.28 & -- \\
& Stream3R & 27.39 & 43.46 & 306.63 & -- \\
& MASt3R-SLAM & 6.72 & 6.47 & 21.29 & 33.99 \\
& VGGT-SLAM 2.0 & 3.53 & 4.20 & 12.47 & 12.42 \\
& LingBot-Map & 3.43 & 4.42 & 47.33 & 16.65 \\
& AMB3R-VO (DA3) & 2.38 & 2.98 & 49.16 & 87.64 \\
& SLAM3R & 6.30 & 21.24 & 190.02 & 327.51 \\
& \textbf{Ours ($\Omega$)} & {2.00} & {2.61} & {8.68} & \underline{\textbf{7.79}} \\
& \textbf{Ours (DA3)} & \underline{\textbf{1.86}} & \underline{\textbf{2.26}} & \underline{\textbf{7.95}} & {9.08} \\

\bottomrule

\end{tabular}
}
\end{table}

%% file: tab/main_recon.tex
\begin{table}[!t]
\centering
\caption{
Scene reconstruction quality measured by accuracy and completeness error (cm). 
Bold: best in each category. 
Underline: our method outperforms all competitors. 
*: Sequences from MH not included due to lack of ground truth.
\dag: evaluated with subsampled input frames on 7-Scenes.
}
\label{tab:main_recon}

\resizebox{0.99\linewidth}{!}{%
\begin{tabular}{l|l|cc|cc|cc}

\toprule

& \multirow{2}{*}{Method} & \multicolumn{2}{c|}{7-Scenes} & \multicolumn{2}{c|}{EuRoC *} & \multicolumn{2}{c}{T \& T}\\

& & Acc. & Com. & Acc. & Com. & Acc. & Com. \\ 

\midrule

\multirow{3}{*}{\rotatebox{90}{Offline}} 

& Scal3R & 3.79 & 6.20 & 9.49 & 13.92 & \textbf{14.32} & 12.88 \\

& SAIL-Recon & \textbf{2.20} & \textbf{4.21} & \textbf{4.66} & \textbf{10.96} & 18.54 & 15.11 \\
& VGGT-Long & 3.79 & 5.81 & 14.60 & 18.21 & 21.72 & \textbf{11.63} \\

\midrule

\multirow{10}{*}{\rotatebox{90}{Online}} 

& Spann3R$^{\dag}$ & 4.13 & 3.30 & 32.13 & 135.90 & -- & -- \\
& TTT3R$^{\dag}$ & 3.89 & 4.90 & 39.18 & 27.43 & -- & -- \\
& Stream3R & 5.22 & 6.39 & 42.50 & 67.12 & -- & -- \\
& MASt3R-SLAM & 3.69 & 3.29 & 6.62 & 9.85 & 23.93 & 18.36 \\
& VGGT-SLAM 2.0 & 2.78 & 5.68 & 6.75 & 11.86 & 17.30 & 10.35 \\
& LingBot-Map & 3.39 & 3.74 & 8.15 & 6.32 & 19.57 & {9.48} \\
& AMB3R-VO (DA3) & 2.96 & 2.85 & 18.34 & 11.65 & 28.82 & 16.05 \\
& SLAM3R & 3.08 & 2.70 & 29.60 & 139.28 & 32.28 & 143.05 \\

& \textbf{Ours ($\Omega$)} & 2.73 & {2.38} & 5.00 & {5.09} & {12.88} & \underline{\textbf{7.55}} \\

& \textbf{Ours (DA3)} & \textbf{2.30} & \underline{\textbf{1.88}} & \textbf{4.85} & \underline{\textbf{4.84}} & \underline{\textbf{12.43}} & \underline{\textbf{7.55}} \\

\bottomrule

\end{tabular}%
}
\end{table}

%% file: tab/cam_spire.tex
\begin{table}[!t]
\centering
\caption{
Trajectory ATE-RMSE (m) on the Oxford Spires dataset. 
Bold: best. Underline: second-best.
}

\label{tab:oxford_ate}

\resizebox{0.97\linewidth}{!}{%
\begin{tabular}{l|cccc|c}

\toprule

\multirow{2}{*}{Method} & chr\_03 & obs\_01 & obs\_02 & ble\_05 & \multirow{2}{*}{Avg.}\\

& \scriptsize{6.2k/265m} & \scriptsize{5.7k/397m} & \scriptsize {5.5k/393m} & \scriptsize {6.8k/386m}\\

\midrule

VGGT-SLAM 2.0  & 1.92 & 4.61 & 4.08 & 4.98 & 3.90 \\
LingBot-Map    & 2.88 & 3.13 & 2.91 & 2.89 & 2.95  \\
AMB3R-VO (DA3) & 5.34 & 22.08 & 21.94 & 32.43 & 20.45 \\

\textbf{Ours ($\Omega$)} & \underline{0.91} & \underline{1.45} & \underline{1.62} & \textbf{1.87} & \underline{1.46} \\

\textbf{Ours (DA3)} & \textbf{0.54} & \textbf{1.02} & \textbf{0.80} & \underline{2.68} & \textbf{1.26} \\

\bottomrule

\end{tabular}%
}
\end{table}

%% file: tab/abl_module.tex
\begin{table}[t]
\centering
\caption{
Ablation on pipeline modules. 
Experiments are conducted on sampled scenes. Each cell reports the ATE-RMSE (cm).
Bold: best. Underline: second-best.
}
\label{tab:pipeline_ablation}
\resizebox{\linewidth}{!}{
\begin{tabular}{l|cccc|c}
\toprule
Ablation & 7S-RK14 & TUM-Floor & EuRoC-MH01 & T\&T-Ignatius & Avg. \\
\midrule

I2P as L2W
& \underline{2.30} & 2.98 & \underline{4.64} & \underline{4.30} & \underline{3.56} \\
I2P as G2C
& 2.67 & 2.73 & 5.71 & 5.83 & 4.24 \\
I2P as both
& 2.51 & 2.76 & 6.17 & 7.06 & 4.63 \\
w/o G2C
& 2.61 & 3.51 & 11.75 & 6.55 & 6.11 \\
BoW (ORB)
& 2.39 & \underline{2.44} & 6.00 & 5.03 & 3.96 \\

\textbf{Ours (Full)}
& \textbf{2.20} & \textbf{2.23} & \textbf{4.40} & \textbf{3.53} & \textbf{3.09} \\

\bottomrule
\end{tabular}
}
\end{table}

%% file: tab/abl_g2c.tex
\begin{table}[t]
\centering
\caption{
Impact of G2C parameters. We report the trajectory error (cm), as well as the average number of keyframes and the total number of G2C triggers. 
Bold: best. Underline: second-best.
}
\label{tab:g2c_ablation}
\resizebox{\columnwidth}{!}{%
\begin{tabular}{l|cccc|c|cc}
\toprule

Parameters & \multicolumn{5}{c|}{ATE-RMSE} & \# Keyframes & \# G2C \\

$\tau_{g}$ / $\tau_{o}$ / $\tau_{c}$ & RK14 & Floor & MH01 & Ignatius
& Avg. & in Loops & Executed \\ 

\midrule

$5/30\%/5$          & 2.33 & \textbf{2.18} & 5.19 & 3.54 & 3.31 & 18.41 & 29 \\
$20/30\%/5$         & \textbf{2.14} & \underline{2.20} & 4.56 & 4.25 & 3.29 & 31.87 & 15 \\

$10/20\%/5$         & 2.23 & 2.26 & \underline{4.46} & 8.08 & 4.26 & 23.00 & 26 \\
$10/40\%/5$         & 2.52 & 2.23 & 4.82 & \textbf{3.50} & \underline{3.27} & 24.52 & 21 \\

$10/30\%/10$        & 2.46 & 3.03 & 4.71 & 4.07 & 3.57 & 21.29 & 14 \\

$\mathbf{10/30\%/5}$ & \underline{2.20} & 2.23 & \textbf{4.40} & \underline{3.53} & \textbf{3.09} & 24.83 & 24 \\

\bottomrule
\end{tabular}%
}
\end{table}

%% file: tab/time.tex
\begin{table*}[t]
\centering

\caption{
Runtime breakdown measured on an NVIDIA RTX 4090 D GPU with an Intel Core i9-14900K CPU.
Load: image loading and preprocessing;
Encode: image encoding and retrieval feature extraction;
I2P: reconstruction initialization from the first two frame;
Retrieval: keyframe similarity computation and anchor selection;
L2W: incremental reconstruction and buffer update;
Detect: loop detection and verification;
G2C: keyframe refinement;
Re-L2W: non-keyframe refinement.
Online FPS: FPS w/o Re-L2W;
Total FPS: end-to-end system FPS;
Memory: peak GPU memory during full-system inference. 
}

\setlength{\tabcolsep}{5pt}
\renewcommand{\arraystretch}{1.12}
\resizebox{0.89\linewidth}{!}{%
\begin{tabular}{l|l|cccccccc|cc|c}
\toprule

& \multirow{2}{*}{Scene (\# Frames)} & 
\multicolumn{8}{c|}{Runtime (seconds)} & 
\multicolumn{2}{c|}{Frame Rate (FPS)} & 
\multirow{2}{*}{Peak GPU Memory (GB)}
\\

& & Load & Encode & I2P & Retrieval & L2W & Detect & G2C & Re-L2W & Online & Total &  \\

\midrule

\multirow{4}{*}{\rotatebox{90}{Ours ($\Omega$)}} 

& TUM: fr1/room (1362) & 11.99 & 20.32 & 0.55 & 7.99 & 43.78 & 9.38 & 8.36 & 34.26 & 13.11 & 9.86 & 9.47 \\
& 7-Scenes: chess/03 (1000) & 12.77 & 14.08 & 0.57 & 3.58 & 29.39 & 2.56 & 3.23 & 24.51 & 14.90 & 10.91 & 8.59 \\
& EuRoC: MH/01 (3682) & 30.85 & 48.21 & 0.57 & 11.11 & 91.13 & 7.90 & 4.98 & 58.62 & 18.68 & 14.40 & 9.12 \\
& Spires: obs/01 (5746) & 76.42 & 77.53 & 0.56 & 51.12 & 178.04 & 29.33 & 56.38 & 154.99 & 11.91 & 9.01 & 16.44 \\

\midrule

\multirow{4}{*}{\rotatebox{90}{Ours (DA3)}} 

& TUM: fr1/room (1362) & 12.28 & 18.83 & 0.27 & 8.34 & 79.96 & 13.38 & 16.76 & 60.01 & 9.00 & 6.44 & 13.80 \\
& 7-Scenes: chess/03 (1000) & 13.00 & 13.59 & 0.28 & 4.11 & 55.61 & 3.88 & 7.74 & 45.62 & 10.07 & 6.90 & 12.77 \\
& EuRoC: MH/01 (3682) & 31.20 & 44.99 & 0.26 & 11.54 & 143.71 & 11.10 & 8.43 & 94.95 & 14.51 & 10.56 & 12.52 \\
& Spires: obs/01 (5746) & 80.73 & 88.48 & 0.28 & 50.30 & 310.34 & 39.75 & 95.04 & 285.00 & 8.59 & 6.03 & 18.32 \\

\bottomrule
\end{tabular}%
}

\label{tab:runtime_breakdown}
\end{table*}

%% file: sec/5_conclusion.tex
\section{Conclusion}
In this paper, we presented SLAM3R-V2, a purely feed-forward dense SLAM system that performs end-to-end camera tracking, scene reconstruction, and loop closure. 
Extensive experiments on diverse datasets demonstrate that it outperforms state-of-the-art dense SLAM approaches in camera tracking and scene reconstruction, while maintaining online inference on a consumer-grade GPU.

%% file: sec/6_statement.tex
\section{LLM Usage Statement}

The idea conception, coding, experimental design and execution, figures and tables, and the first draft of the paper were all carried out by the authors personally. 

LLMs were used only for code debugging, grammar checking, and paper revision.

%% file: sec/X_supp.tex
\appendix

\section*{Supplementary Material}

\noindent
The appendix provides the additional supplemental material that cannot be included in the main paper due to its
page limit. The content is organized as
follows:

\begin{itemize}
\item Implementation details of network and training (Section~\ref{sec:supp_net}).
\item Implementation details of the SLAM system (Section~\ref{sec:supp_system}).
\item Details of the experimental evaluation (Section~\ref{sec:supp_exp}).
\item Discussion of limitations (Section~\ref{sec:supp_limit}).
\end{itemize}

\section{Network Implementation Details}
\label{sec:supp_net}

\subsection{Network Design}

Our network design follows the principle of simplicity.
Detailed parameter settings are provided in Table~\ref{tab:training-settings}.

\begin{figure}[!tbh]
\centering
\includegraphics[width=0.97\linewidth]{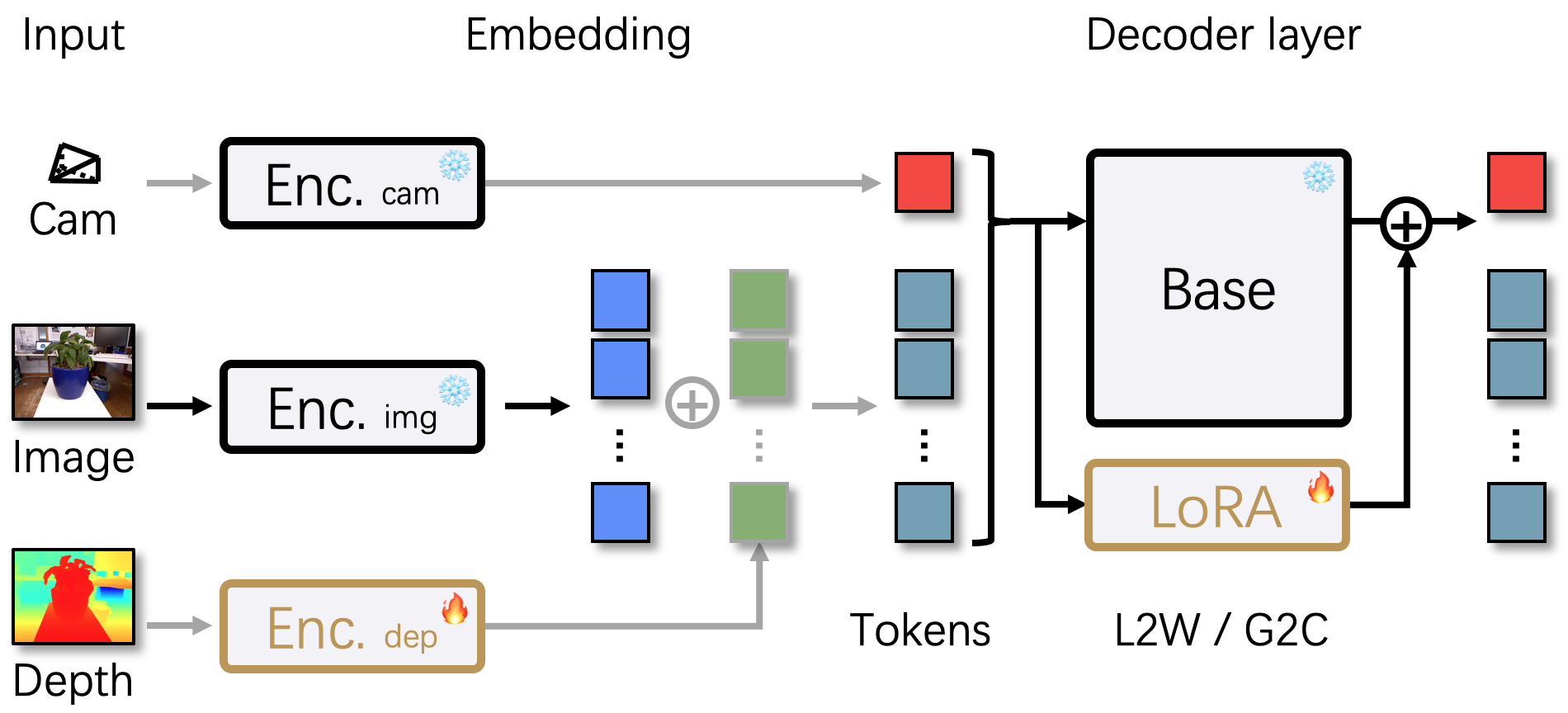}
\caption{
Illustration of input embedding and LoRA adaptation. This figure serves as a complement to Figure~\ref{fig:network} in the main paper. 
}
\label{fig:emb_lora}
\end{figure}

\begin{figure}[!tbh]
\centering
\includegraphics[width=0.75\linewidth]{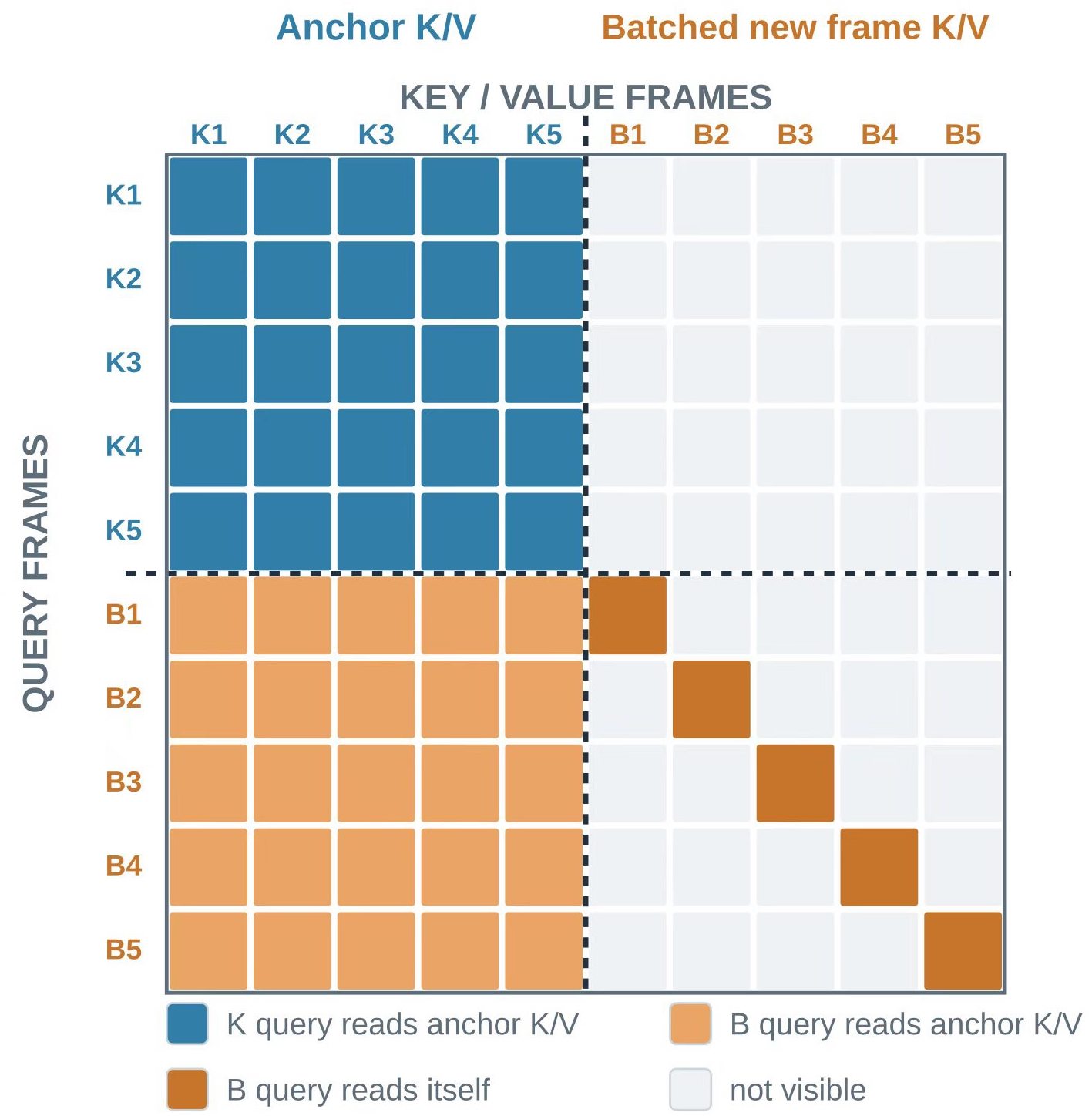}
\caption{
Unidirectional attention in L2W for multi-query co-reconstruction. Anchor frames attend only to one another, whereas each query frame attends only to the anchors and itself. 
}
\label{fig:attn_dir}
\end{figure}

\input{tab/training_settings}

\paragraph{DA3 as Base Model}
By default, we use DA3-GIANT-1.15B~\cite{depthanything3} as the backbone. As illustrated in Fig.~\ref{fig:emb_lora}, it can be viewed as a 13-block image encoder with intra-frame attention, followed by a 27-block decoder that alternates between intra- and inter-frame attention. Camera input is represented as a 9D vector containing the focal lengths $f_x$ and $f_y$, a rotation quaternion, and a translation vector. This vector is processed by the backbone's camera encoder to replace the void camera token, while frames without camera input retain the void token. We concatenate the depth map and its validity mask along the channel dimension and patchify the result with a convolutional layer. The resulting depth patch embeddings are aligned in shape with the image patch tokens and are injected before the first decoder block and each subsequent intra-frame attention layer. 
LoRA adapters are applied to the layers of all decoder blocks. Depth encoder is jointly optimized during training.

In decoder layers with inter-frame attention, anchor frames attend to one another bidirectionally, while each new frame attends only to the anchors and itself (Fig.~\ref{fig:attn_dir}). This asymmetric design allows a variable number of new frames to share cached anchor K/V, enabling flexible multi-query co-reconstruction without repeated anchor computation.

\paragraph{VGGT-$\Omega$ as Base Model}
We also develop a variant built on the VGGT-$\Omega$-1B~\cite{wang2026vggtomega} backbone, which consists of 24 encoder blocks and 48 decoder blocks. Compared with the default model, it uses an MLP camera encoder trained from scratch. The resulting camera embeddings are added to the learnable camera tokens before each intra-frame attention layer in the decoder, with a dedicated token marking the identity-pose view.
LoRA adapters are applied to the layers of all decoder blocks. Camera and depth embeddings are jointly optimized during training.

\subsection{Training Details}

\paragraph{Training Data}
Our training data consists of seven public datasets: 
Aria Synthetic Environments~\cite{avetisyan2024scenescript}, 
Co3D V2~\cite{reizenstein2021common},
MapFree~\cite{arnold2022mapfree}, 
Replica~\cite{straub2019replica}, 
ScanNet V2~\cite{dai2017scannet}, 
ScanNet++ V2~\cite{yeshwanth2023scannet++}, 
and
TartanAir~\cite{wang2020tartanair}.
Each training sample consists of 10--12 frames selected using dataset-specific sampling strategies. CO3D combines uniform and random sampling within a bounded frame range, and MapFree combines temporal and overlap-based sampling, while the remaining datasets use fixed frame intervals.

Photometric augmentation parameters are shared across all frames in a sample with probability 95\%; otherwise, they are sampled independently per frame. The augmentations include color jitter (probability 90\%), random grayscale conversion (5\%), JPEG compression (10\%), and low-resolution degradation by downsampling and upsampling (5\%). Crop augmentation parameters are shared across frames with a separate probability of 95\%.

\begin{figure*}[!th]
  \centering
  \includegraphics[width=\textwidth]{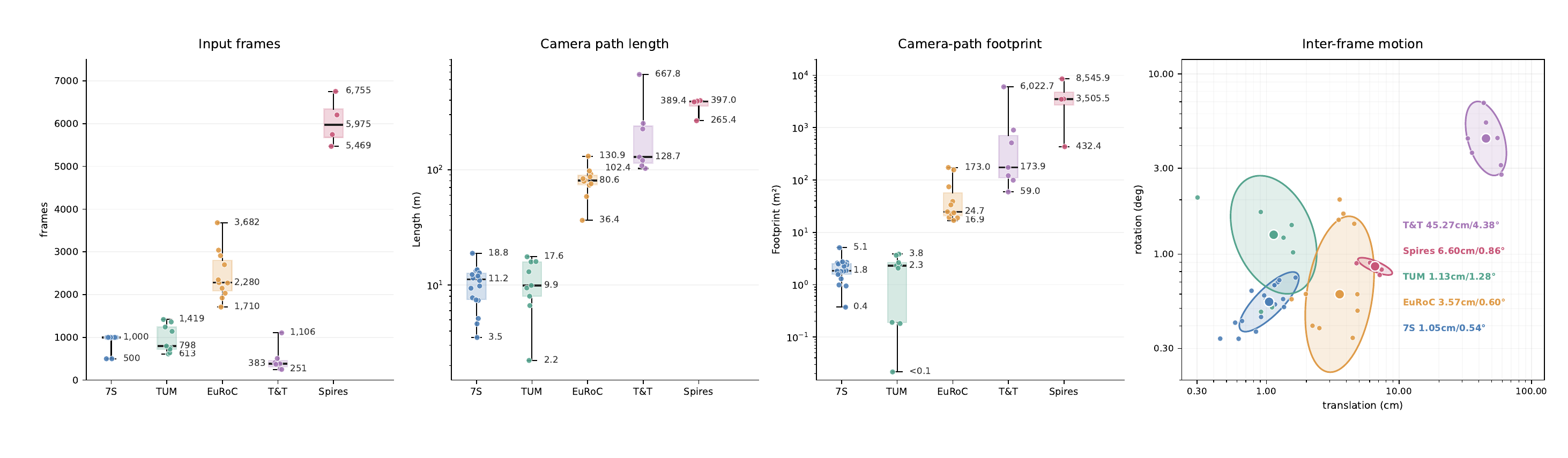}
  \caption{Dataset scale and inter-frame camera motion across five benchmarks.}
  \label{fig:dataset_distri}
\end{figure*}

\begin{figure}[!tb]
\centering
\includegraphics[width=0.97\linewidth]{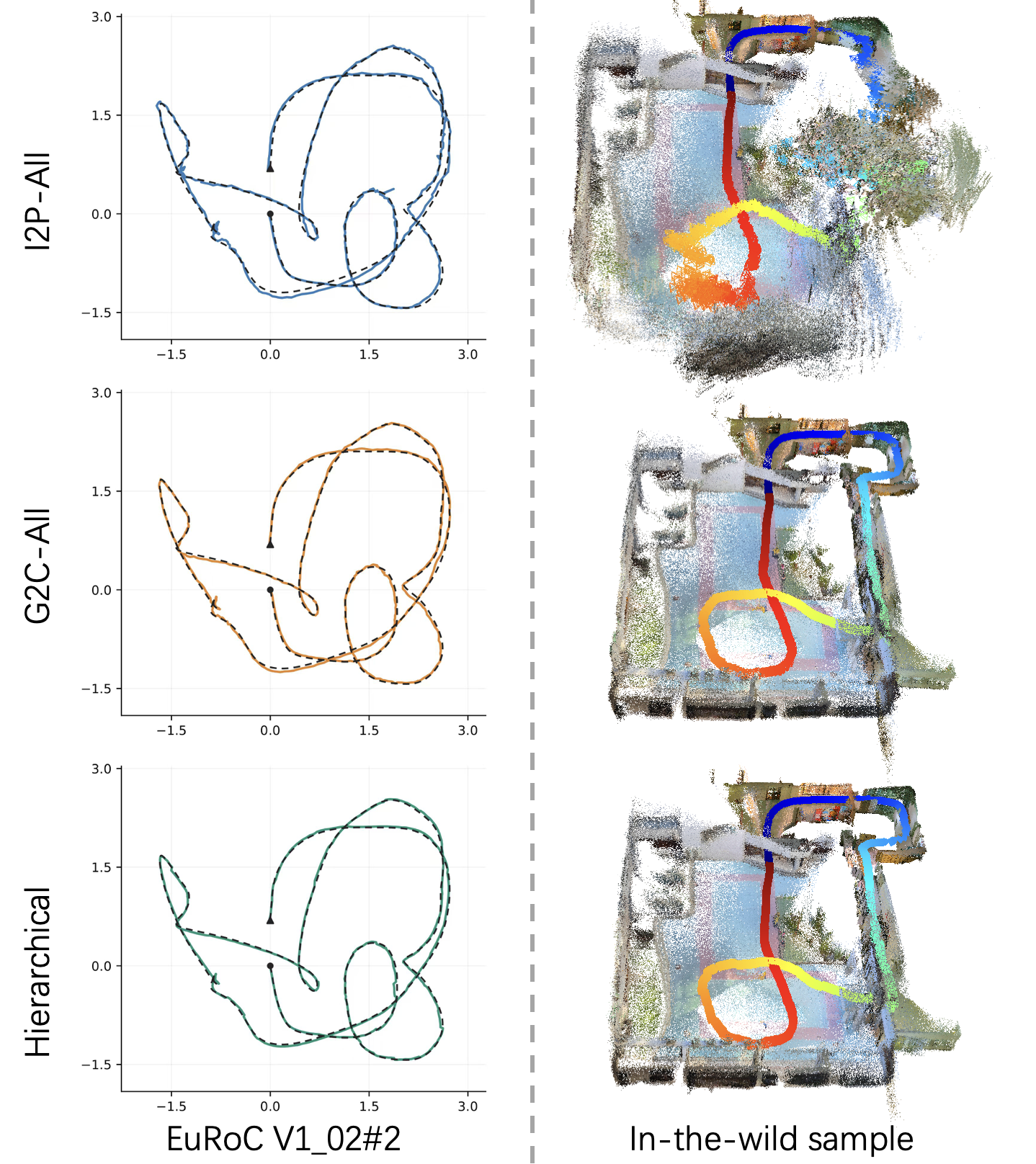}
\caption{
Visual comparison of loop refinement strategies.
}
\label{fig:hier}
\end{figure}

\paragraph{Training Loss}

Our model takes decoupled camera and depth as input and predicts them as output, enabling explicit coordinate transformations and scale normalization. We use canonicalization to facilitate training and generalization. For L2W and G2C training, we first transform the input anchors into the coordinate system of a selected anchor and then normalize the scale by computing the scale factor
\begin{equation}
\rho = \frac{1}{|\mathcal{V}|}
\sum_{i \in \mathcal{V}} \lVert \mathbf{X}_i \rVert_2,
\end{equation}
where $\mathcal{V}$ contains the valid point indices across the input anchors, and $\mathbf{X}_i$ denotes a point unprojected from depth and camera into the selected coordinate system. We normalize the input depths and camera translations by dividing them by $\rho$.
The ground truth is expressed in the same coordinate frame and aligned to the normalized input scale.

The training objective combines camera, depth, and point losses, and we retain the formulations used in the base model. 
For the DA3 version, we apply L1 supervision to the 9D camera representation (rotation quaternion $\mathbf{q}$, translation vector $\mathbf{t}$, and field of view $\boldsymbol{\phi}$) and to the ray map $\mathbf{r}$: 

\begin{equation}
\begin{aligned}
\mathcal{L}_{\mathrm{cam}}
={}&
\frac{
\left\lVert
\sigma\hat{\mathbf{q}}-\mathbf{q}^{*}
\right\rVert_1}{4}
+
\frac{
\left\lVert
\hat{\mathbf{t}}-\mathbf{t}^{*}
\right\rVert_1}{3}
+
\frac{
\left\lVert
\hat{\boldsymbol{\phi}}-\boldsymbol{\phi}^{*}
\right\rVert_1}{2}
\\
&+
\frac{1}{|\mathcal{G}|}
\sum_{p\in\mathcal{G}}
\frac{
\left\lVert
\hat{\mathbf{r}}_{p}-\mathbf{r}^{*}_{p}
\right\rVert_1}{6} .
\end{aligned}
\end{equation}

Here, $\mathcal{G}$ denotes the set of all ray-grid locations, and $\sigma$ resolves the quaternion sign ambiguity. Hats and $^*$ denote predictions and ground truth, respectively.
We use a confidence-weighted L1 depth loss:

\begin{equation}
\mathcal{L}_{\mathrm{dep}}
=
\frac{1}{|\Omega|}
\sum_{p\in\Omega}
\left[
s_{p}
\left\lVert\hat d_{p}-d^{*}_{p}\right\rVert_1
-\eta\log s_{p}
\right] .
\end{equation}

Here, $\Omega$ contains valid depth pixels, $s_p$ is the confidence score of the pixel predicted along with the depth value $d_p$, and $\eta$ is set to $0.2$. We use an L1 point loss computed from predicted depths and ground-truth rays: 

\begin{equation}
\begin{aligned}
\mathcal{L}_{\mathrm{pts}}
&=
\frac{1}{|\Omega|}
\sum_{p\in\Omega}
\frac{
\left\lVert
\widetilde{\mathbf{X}}_{p}
-\mathbf{X}^{*}_{p}
\right\rVert_1
}{3} .
\end{aligned}
\end{equation}

Here, $\widetilde{\mathbf{X}}$ denotes 3D points derived from the ray map and depth. The total loss is:

\begin{equation}
\mathcal{L}
= \lambda_{\mathrm{cam}}\mathcal{L}_{\mathrm{cam}}
+ \lambda_{\mathrm{dep}}\mathcal{L}_{\mathrm{dep}}
+ \lambda_{\mathrm{pts}}\mathcal{L}_{\mathrm{pts}}, 
\end{equation}

and we set $\lambda_{\mathrm{cam}} = \lambda_{\mathrm{dep}} = \lambda_{\mathrm{pts}} = 1$.

For the VGGT-$\Omega$ version, camera supervision combines an L2 translation loss, a geodesic rotation loss, and a smooth L1 loss on focal lengths normalized by image width. The depth loss is confidence-weighted with additional relative-depth weighting. The point loss measures L2 distances between ground-truth points and points reconstructed from predicted depths and camera parameters.

\section{SLAM System Implementation Details}
\label{sec:supp_system}

This section provides additional implementation details of our SLAM system, covering initialization, buffer maintenance, multi-query co-reconstruction, and loop refinement.

\paragraph{Initial Refinement}
To reduce latency, we initialize scene reconstruction using the first two frames. However, limited camera motion between these frames can lead to inaccurate initialization and increased drift in subsequent reconstruction. To mitigate this, after collecting the first five keyframes, our system applies G2C to them to stabilize the initial reconstruction and reduce early drift.

\paragraph{Buffer Details}
To limit retrieval cost, we maintain a buffer of at most $L=200$ keyframes using reservoir sampling~\cite{liu2025slam3r}. Keyframes evicted from the buffer set remain in the map and will still participate in G2C refinement. For each keyframe, we store $(I, C, D, S)$. In our implementation, we additionally store retrieval features (SALAD~\cite{izquierdo2024optimal}) and cache encoder features (KV cache) for efficiency.

\paragraph{Multi-Query Co-Reconstruction}
Since consecutive frames often retrieve similar keyframes, we reuse anchors and batch query frames for co-reconstruction. For the first incoming query frame $i$ in the stream, we retrieve at most $K=5$ anchors from the buffer. 
Up to $B=5$ subsequent frames (to bound the waiting latency) are compared against these anchors using SALAD and added to the batch in order, until a frame is encountered whose mean similarity to these anchors falls below 95\% of the mean similarity of frame $i$ to the same anchors. 
During L2W inference, we read out only the reconstructions of the query frames and omit predicting the anchor frames.

\input{tab/hier_refinement}

\paragraph{Details of Loop Refinement}
After adding a new keyframe, the system performs loop detection unless G2C is disabled by $\tau_c$. 
The newly added keyframe serves as the query, and we detect whether any of the retrieved anchors are separated from it by more than $\tau_g$ keyframes. 
We then verify each candidate in descending similarity order, stopping at the first one that passes verification. We run L2W with the current keyframe as the query and the candidate as the sole anchor, conditioned on the anchor's reconstructed pose and depth. We compute overlap using the newly predicted query geometry to avoid missing loops under large drift (e.g., the loop in Fig.~\ref{fig:spires}). The loop is confirmed when the overlapping pixel ratio exceeds $\tau_o$. 
To further avoid false positives, we also provide an option to compare the query-to-anchor relative pose estimated by L2W with that in the existing map, using relaxed relative-pose thresholds: a rotation residual below $45^\circ$ and a translation residual less than $2\times$ the anchor's mean depth. 
For refinement, we canonicalize the loop geometry using its earliest frame as the identity-pose reference. The refined loop is then aligned in scale using this frame's original depth and transformed back into the global map using its original global pose. 

We also provide optional implementation strategies to further reduce GPU memory usage in G2C. Specifically, intermediate features are processed in smaller serial batches. When a loop contains {more than 128 keyframes}, we temporarily offload intermediate features to the CPU. These strategies have a marginal impact on inference speed.

\section{Experiment Details}
\label{sec:supp_exp}

\subsection{Datasets and Evaluation Protocol}

\paragraph{Dataset statistics}
We evaluate our method on the test split of 7-Scenes~\cite{shotton2013scene}, the handheld SLAM sequences of TUM RGB-D~\cite{sturm12iros}, all sequences of EuRoC~\cite{Burri25012016}, the training split of Tanks and Temples~\cite{knapitsch2017tanks}, and Oxford Spires~\cite{tao2025spires}. 
We observe that the official pseudo ground-truth annotations in 7-Scenes suffer from accumulated drift and are therefore insufficiently accurate for evaluating global consistency. We thus adopt camera poses obtained via structure-from-motion (SfM)~\cite{Brachmann2021ICCV} and aligned depth maps from~\cite{brachmann2021dsacstar}. Figure~\ref{fig:dataset_distri} reports dataset statistics that further illustrate the distribution across the diverse evaluation datasets.

\paragraph{Evaluation Protocol}
To evaluate our method, we resize input images to the nearest training resolution listed in Table~\ref{tab:training-settings} while preserving their original aspect ratio as closely as possible. We use the evo package~\cite{grupp2017evo} to evaluate the predicted camera trajectories. 
Courthouse and Church from T\&T are excluded from pose evaluation due to large discontinuities in their official trajectories. For scene reconstruction, we use truncated signed distance function (TSDF) fusion to construct ground-truth scene points for 7-Scenes. For EuRoC, the ground truth consists of full-room LiDAR scans of the Vicon rooms; we project these scans into each RGB view and retain the nearest point at each pixel to obtain the ground-truth points visible in each sequence. When evaluating on the T\&T dataset, we remove predicted points that fall in sky regions identified by SkySeg~\cite{liba2020sky} for each method. 
We sample 200K points from each predicted and ground-truth point cloud to compute accuracy and completeness.

\input{tab/cam_7s}
\input{tab/cam_tandt}
\input{tab/psnr_tandt}

\subsection{Extended Results}

Due to space limitations, the main paper reports streamlined results and only part of the analysis. This section presents detailed experimental results for the comparisons and ablation studies not included in the main paper, as well as for baselines excluded from the main paper due to fairness concerns: e.g., they require larger computing resources or rely on sampling that produces incomplete predictions.

\paragraph{Hierarchical Refinement}
To demonstrate the advantages of our proposed hierarchical refinement mechanism, 
we collect snapshots from representative loops during inference and refine them using three different strategies. 
Our default strategy, denoted Hierarchical, first applies G2C to keyframes and then re-registers non-keyframes with L2W. G2C-All applies G2C to all frames, whereas I2P-All applies I2P to all frames and is thus equivalent to the original base model. 
Table~\ref{tab:loop_correction_comparison} reports the results. Our hierarchical strategy not only limits computational overhead (GPU memory usage under 24GB) but also achieves accuracy comparable to that of G2C-All. Its superior performance over I2P-All further demonstrates that the effectiveness of our approach extends beyond that of the base model. 
Additional visual comparisons are presented in Figure~\ref{fig:hier}.

\paragraph{Per-Scene Results for Camera Tracking and Scene Reconstruction}
Tables~\ref{tab:cam_7s}, \ref{tab:cam_tum}, \ref{tab:cam_euroc}, \ref{tab:cam_tandt}, \ref{tab:pts_7s}, \ref{tab:pts_euroc}, and~\ref{tab:pts_tandt} report detailed results for camera tracking and scene reconstruction, complementing Tables~\ref{tab:main_pose} and~\ref{tab:main_recon} in the main paper.
We also evaluate additional baselines omitted from the main paper due to computational limits or incomplete predictions over the full sequence, including FastVGGT~\cite{shen2025fastvggt}, VGGT-Omega~\cite{wang2026vggtomega}, CUT3R~\cite{wang2025continuous}, VGGT-SLAM~\cite{maggio2025vggt} and SLAM-Former~\cite{yuan2025slam}.
FastVGGT and VGGT-Omega are evaluated on an NVIDIA H200 GPU to accommodate as many input frames as possible, while the remaining methods use an NVIDIA L40 GPU.
On TUM RGB-D, we also report results on the more challenging fr2 and fr3 sequences.
These detailed results further demonstrate that our method outperforms both offline and online baselines.

\paragraph{Novel View Synthesis}
Following ACE0~\cite{brachmann2024acezero}, we evaluate novel view synthesis on T\&T using PSNR to mitigate the impact of imperfect pseudo-ground-truth poses. We report results both before and after the BARF-style post-refinement proposed by SAIL-Recon~\cite{deng2025sail}. As shown in Table~\ref{tab:tandt_psnr}, our method outperforms offline baselines such as ACE0 and ScaL3R~\cite{xie2026scal3rscalabletesttimetraining}, and even surpasses COLMAP after our post-refinement.

\input{tab/cam_tum}
\input{tab/cam_euroc}

\input{tab/pts_7s}
\input{tab/pts_euroc}
\input{tab/pts_tandt}

\begin{figure*}[!tbh]
\centering
\includegraphics[width=0.99\linewidth]{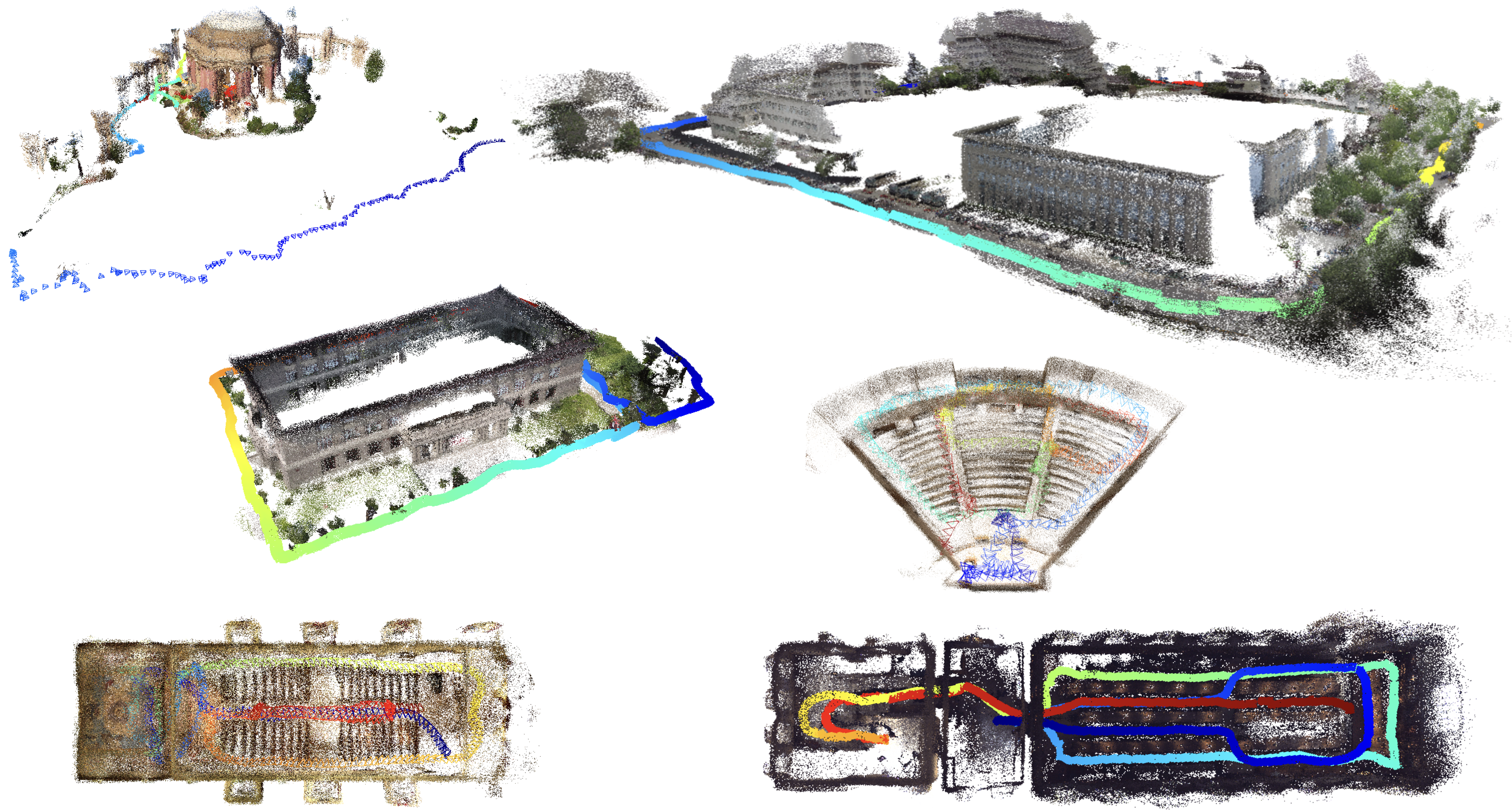}
\caption{
3D reconstruction results of the proposed SLAM3R-V2 system.
}
\label{fig:supp_gallery}
\end{figure*}

\section{Limitation}
\label{sec:supp_limit}

While our proposed approach significantly upgrades SLAM3R and compares favorably with other state-of-the-art methods, it is not perfect and suffers from several limitations.
First, our method is inherently bounded by the capability of geometric foundation models. Since our LoRA adaptations are trained only on small windows (at most 12 frames) of static scenes, we cannot yet handle loop closure under large drift or in highly dynamic scenes, such as kilometer-scale driving sequences.
Second, when no loop is detected, pose and scale errors can still accumulate. Multi-step cascaded training on long sequences and native multimodal conditioning (e.g., depth cameras, calibrated rigs, LiDAR, and IMU) are promising directions to mitigate this.
Third, we do not handle long-term kidnapping scenarios such as prolonged occlusion, where vision-only retrieval may lose track and IMU input could help.

%% file: tab/training_settings.tex
\begin{table*}[t]
\centering
\small
\setlength{\tabcolsep}{4pt}
\renewcommand{\arraystretch}{1.2}
\caption{Parameter and training settings for SLAM3R-V2 (VGGT-$\Omega$) and SLAM3R-V2 (DA3). }
\label{tab:training-settings}
\begin{tabular}{p{0.20\textwidth}p{0.36\textwidth}p{0.36\textwidth}}
\hline
Setting & SLAM3R-V2 (VGGT-$\Omega$) & SLAM3R-V2 (DA3) \\
\hline
Base model
& VGGT-$\Omega$-1B-416
& DA3-Giant-1.15B \\

\# Encoder / decoder blocks
& 24 / 48
& 13 / 27 \\

Trainable modules
& {\raggedright
  Decoder LoRA, camera/depth encoder,
  and camera/register tokens.\par}
& {\raggedright
  Decoder LoRA, depth encoder,
  and camera token.\par}
\\

Trainable parameters
& 141.77M
& 102.91M \\

Training resolutions
& {\raggedright
 $416\times416$, $480\times368$, $512\times336$,
  $512\times320$, $512\times288$\par}
& {\raggedright
 $504\times504$, $504\times392$, $504\times336$,
  $504\times322$, $504\times280$, $504\times252$\par}
\\

\hline

LoRA $(rank,\alpha)$ & \multicolumn{2}{p{0.72\textwidth}}{$(64,64)$} \\

Frames per window
& \multicolumn{2}{p{0.72\textwidth}}{
  Randomly sample 10--12 frames.} \\

Samples per epoch
& \multicolumn{2}{p{0.72\textwidth}}{4,800} \\

Dataset allocation
& \multicolumn{2}{p{0.72\textwidth}}{\raggedright
  Samples per epoch: ScanNet++ 1,200; Aria 1,200;
  MapFree 800; TartanAir 600; Co3D 400;
  ScanNet 400; Replica 200.\par} \\

Training epochs
& \multicolumn{2}{p{0.72\textwidth}}{100} \\

Effective batch size
& \multicolumn{2}{p{0.72\textwidth}}{8} \\

Optimizer
& \multicolumn{2}{p{0.72\textwidth}}{AdamW, weight decay 0.05.} \\

Learning rate
& \multicolumn{2}{p{0.72\textwidth}}{
  $10^{-4}$ to $10^{-6}$.} \\

Learning-rate schedule
& \multicolumn{2}{p{0.72\textwidth}}{
  2-epoch warm-up followed by cosine decay.} \\
\hline
\end{tabular}
\end{table*}

%% file: tab/hier_refinement.tex
\begin{table*}[t]
\centering
\small
\caption{
Comparison of loop-closure refinement strategies on a set of sampled representative loops. ATE, accuracy (Acc.), and completeness (Com.) are reported in centimeters. Mem. reports peak allocated GPU memory in GiB during loop correction on an NVIDIA H200 GPU. The best values are highlighted in bold.
}
\label{tab:loop_correction_comparison}

\resizebox{0.89\linewidth}{!}{%
\begin{tabular}{l*{10}{c}}
    \toprule
    & & \multicolumn{3}{c}{I2P-All}
      & \multicolumn{3}{c}{G2C-All}
      & \multicolumn{3}{c}{Hierarchical} \\
    \cmidrule(lr){3-5}\cmidrule(lr){6-8}\cmidrule(l){9-11}
    Dataset / Loop & \# Non-key / Key
      & ATE & Acc. / Com. & Mem.
      & ATE & Acc. / Com. & Mem.
      & ATE & Acc. / Com. & Mem. \\
    \midrule
    T\&T-Truck~\#1 & 93 / 31
      & 4.04 & 5.96 / 2.85 & 14.43
      & \textbf{2.96} & \textbf{4.48} / 2.36 & 15.87
      & 3.73 & 5.13 / \textbf{2.22} & \textbf{8.56} \\
    T\&T-Caterpillar~\#1 & 103 / 20
      & 4.57 & 6.97 / 2.83 & 14.36
      & \textbf{3.64} & \textbf{5.53} / \textbf{2.60} & 15.79
      & 3.97 & 8.10 / 2.79 & \textbf{8.37} \\
    7S-Office/07~\#1 & 438 / 19
      & 2.38 & 3.72 / 2.98 & 49.04
      & \textbf{1.83} & \textbf{2.43} / \textbf{2.13} & 56.48
      & 2.00 & 3.41 / 2.19 & \textbf{10.94} \\
    7S-RedKitchen/14~\#1 & 326 / 12
      & \textbf{1.13} & 3.66 / 3.76 & 37.86
      & 1.27 & \textbf{2.91} / 3.10 & 43.36
      & 1.37 & 3.44 / \textbf{2.90} & \textbf{10.88} \\
    EuRoC-V102~\#1 & 284 / 31
      & 3.47 & 6.08 / 7.30 & 30.42
      & \textbf{2.69} & 5.67 / 6.88 & 34.63
      & 3.26 & \textbf{5.58} / \textbf{5.78} & \textbf{10.16} \\
    EuRoC-V102~\#2 & 608 / 67
      & 4.77 & 5.34 / 4.49 & 58.22
      & 3.38 & \textbf{3.66} / 4.03 & 67.24
      & \textbf{3.20} & 4.72 / \textbf{3.94} & \textbf{12.17} \\
    EuRoC-V102~\#3 & 1237 / 125
      & 3.87 & 4.23 / 3.88 & 111.27
      & 3.37 & \textbf{3.09} / \textbf{3.42} & 129.47
      & \textbf{3.15} & 4.13 / 3.52 & \textbf{17.42} \\
    EuRoC-V103~\#1 & 1027 / 91
      & 4.34 & 4.78 / 5.22 & 92.43
      & \textbf{3.28} & \textbf{3.12} / \textbf{4.13} & 107.37
      & 4.05 & 4.62 / 4.59 & \textbf{14.34} \\
    \midrule
    {Average} & 514.5 / 49.5
      & 3.57 & 5.09 / 4.16 & 51.00
      & \textbf{2.80} & \textbf{3.86} / 3.58 & 58.78
      & 3.09 & 4.89 / \textbf{3.49} & \textbf{11.61} \\
    \bottomrule
\end{tabular}
}
\end{table*}

%% file: tab/cam_7s.tex
\begin{table}[!tb]
\centering
\caption{Camera pose ATE-RMSE (cm) on 7-Scenes. Average results are computed over all test sequences. Bold: best in each category. Underline: our method outperforms all competitors. Methods and results shown in gray use different evaluation settings and are excluded from best-result comparisons.}
\label{tab:cam_7s}

\setlength{\tabcolsep}{3pt}
\resizebox{\columnwidth}{!}{%
\begin{tabular}{c|l|ccccccc|c}
\toprule
 & Method & Chess & Fire & Heads & Office & Pumpkin & Kitchen & Stairs & Average \\
\midrule
\multirow{5}{*}{\rotatebox[origin=c]{90}{Offline}}
 & Scal3R & 5.05 & 7.24 & 6.24 & 9.01 & 12.20 & 7.70 & 8.70 & 8.18 \\
 & SAIL-Recon & \textbf{1.75} & \textbf{1.74} & \textbf{1.73} & \textbf{6.91} & \textbf{2.35} & \textbf{2.40} & \textbf{4.29} & \textbf{3.42} \\
 & \textcolor{gray}{FastVGGT$^{1}$} & \textcolor{gray}{1.91} & \textcolor{gray}{1.68} & \textcolor{gray}{2.01} & \textcolor{gray}{7.90} & \textcolor{gray}{2.86} & \textcolor{gray}{2.50} & \textcolor{gray}{3.24} & \textcolor{gray}{3.64} \\
 & VGGT-Long & 6.18 & 6.39 & 5.86 & 9.51 & 13.42 & 7.84 & 6.27 & 8.20 \\
 & \textcolor{gray}{VGGT-Omega$^{1}$} & \textcolor{gray}{1.30} & \textcolor{gray}{1.06} & \textcolor{gray}{1.14} & \textcolor{gray}{3.55} & \textcolor{gray}{2.29} & \textcolor{gray}{2.05} & \textcolor{gray}{4.87} & \textcolor{gray}{2.48} \\
\midrule
\multirow{13}{*}{\rotatebox[origin=c]{90}{Online}}
& \textcolor{gray}{Spann3R$^{2}$} & \textcolor{gray}{5.77} & \textcolor{gray}{6.20} & \textcolor{gray}{4.35} & \textcolor{gray}{17.87} & \textcolor{gray}{12.64} & \textcolor{gray}{12.19} & \textcolor{gray}{9.75} & \textcolor{gray}{11.42} \\
& \textcolor{gray}{CUT3R$^{2}$} & \textcolor{gray}{4.61} & \textcolor{gray}{15.35} & \textcolor{gray}{13.77} & \textcolor{gray}{17.38} & \textcolor{gray}{9.36} & \textcolor{gray}{7.50} & \textcolor{gray}{6.81} & \textcolor{gray}{10.73} \\
& \textcolor{gray}{TTT3R$^{2}$} & \textcolor{gray}{4.52} & \textcolor{gray}{5.96} & \textcolor{gray}{6.33} & \textcolor{gray}{12.99} & \textcolor{gray}{9.16} & \textcolor{gray}{6.32} & \textcolor{gray}{9.92} & \textcolor{gray}{8.28} \\
 & Stream3R & 3.82 & 4.06 & 12.11 & 59.22 & 11.55 & 28.68 & 30.85 & 27.39 \\
 & MASt3R-SLAM & 5.73 & 5.76 & 4.00 & 6.50 & 7.50 & 7.50 & 7.70 & 6.72 \\
 & \textcolor{gray}{SLAM-Former$^{3}$} & \textcolor{gray}{1.56} & \textcolor{gray}{1.92} & \textcolor{gray}{1.56} & \textcolor{gray}{5.07} & \textcolor{gray}{5.15} & \textcolor{gray}{4.08} & \textcolor{gray}{2.44} & \textcolor{gray}{3.57} \\
 & \textcolor{gray}{VGGT-SLAM$^{3}$} & \textcolor{gray}{2.76} & \textcolor{gray}{3.34} & \textcolor{gray}{1.65} & \textcolor{gray}{6.37} & \textcolor{gray}{4.95} & \textcolor{gray}{2.32} & \textcolor{gray}{6.37} & \textcolor{gray}{4.09} \\
 & VGGT-SLAM 2.0 & 2.42 & 2.36 & 3.64 & 4.72 & 4.00 & 3.59 & 2.79 & 3.53 \\
 & LingBotMap & 2.21 & 3.08 & 2.57 & 4.05 & 3.52 & 3.03 & 5.08 & 3.43 \\
 & AMB3R-VO (DA3) & 1.18 & 1.95 & 1.40 & 4.15 & 2.25 & 2.14 & \textbf{1.66} & 2.38 \\
 & SLAM3R & 5.91 & 4.58 & 3.62 & 5.47 & 6.93 & 7.00 & 9.04 & 6.30 \\
 & \textbf{Ours ($\Omega$)} & \underline{\textbf{1.12}} & 1.29 & \underline{\textbf{1.07}} & 2.71 & \underline{\textbf{1.72}} & \underline{\textbf{1.85}} & 3.31 & 2.00 \\
 & \textbf{Ours (DA3)} & 1.33 & \underline{\textbf{1.03}} & 1.19 & \underline{\textbf{2.47}} & 1.77 & 1.95 & 2.20 & \underline{\textbf{1.86}} \\
\bottomrule
\end{tabular}%
}

\par\smallskip
\parbox{\columnwidth}{\scriptsize
$^{1}$ Evaluated on an NVIDIA H200 GPU.
$^{2}$ Evaluated with subsampled input frames.
$^{3}$ Evaluated on keyframes output only.
}
\end{table}

%% file: tab/cam_tandt.tex
\begin{table}[!tb]
\centering
\caption{Camera pose ATE-RMSE (cm) on Tanks and Temples.  Bold: best in each category. Underline: our method outperforms all competitors. Methods and results shown in gray use different evaluation settings and are excluded from best-result comparisons.}
\label{tab:cam_tandt}

\setlength{\tabcolsep}{3pt}
\resizebox{\columnwidth}{!}{%
\begin{tabular}{c|l|ccccc|c}
\toprule
 & Method & Barn & Caterpillar & Ignatius & Meetingroom & Truck & Average \\
\midrule
\multirow{5}{*}{\rotatebox[origin=c]{90}{Offline}}
 & Scal3R & 36.72 & 29.37 & 13.45 & \textbf{9.10} & \textbf{7.20} & \textbf{19.17} \\
 & SAIL-Recon & \textbf{28.94} & 40.48 & 18.71 & 10.22 & 11.84 & 22.04 \\
 & \textcolor{gray}{FastVGGT$^{1}$} & \textcolor{gray}{24.52} & \textcolor{gray}{10.93} & \textcolor{gray}{6.30} & \textcolor{gray}{11.54} & \textcolor{gray}{9.05} & \textcolor{gray}{12.47} \\
 & VGGT-Long & 52.97 & \textbf{21.02} & \textbf{7.80} & 15.06 & 8.15 & 21.00 \\
 & \textcolor{gray}{VGGT-Omega$^{1}$} & \textcolor{gray}{16.97} & \textcolor{gray}{3.72} & \textcolor{gray}{2.59} & \textcolor{gray}{4.22} & \textcolor{gray}{2.28} & \textcolor{gray}{5.96} \\
\midrule
\multirow{9}{*}{\rotatebox[origin=c]{90}{Online}}
 & MASt3R-SLAM & 62.45 & 31.24 & 29.22 & 31.12 & 15.93 & 33.99 \\
 & \textcolor{gray}{SLAM-Former$^{3}$} & \textcolor{gray}{29.97} & \textcolor{gray}{9.48} & \textcolor{gray}{6.30} & \textcolor{gray}{20.03} & \textcolor{gray}{8.60} & \textcolor{gray}{14.88} \\
 & \textcolor{gray}{VGGT-SLAM$^{3}$} & \textcolor{gray}{34.78} & \textcolor{gray}{16.83} & \textcolor{gray}{6.43} & \textcolor{gray}{18.27} & \textcolor{gray}{10.73} & \textcolor{gray}{17.41} \\
 & VGGT-SLAM 2.0 & 23.06 & 8.68 & 5.62 & 16.54 & 8.19 & 12.42 \\
 & LingBotMap & 32.52 & 13.99 & 9.64 & 10.44 & 16.68 & 16.65 \\
 & AMB3R-VO (DA3) & 366.62 & 22.44 & 5.82 & 36.46 & 6.86 & 87.64 \\
 & SLAM3R & 1242.53 & 39.45 & 20.94 & 79.50 & 255.15 & 327.51 \\
 & \textbf{Ours ($\Omega$)} & \underline{\textbf{18.25}} & \underline{\textbf{6.64}} & \underline{\textbf{3.33}} & \underline{\textbf{7.00}} & \underline{\textbf{3.75}} & \underline{\textbf{7.79}} \\
 & \textbf{Ours (DA3)} & 22.14 & 7.14 & 3.53 & 8.84 & \underline{\textbf{3.75}} & 9.08 \\
\bottomrule
\end{tabular}%
}

\par\smallskip
\parbox{\columnwidth}{\scriptsize
$^{1}$ Evaluated on an NVIDIA H200 GPU.
$^{2}$ Evaluated with subsampled input frames.
$^{3}$ Evaluated on keyframes output only.
}
\end{table}

%% file: tab/psnr_tandt.tex
\begin{table}[!tb]
\centering
\caption{Novel-view synthesis PSNR on Tanks and Temples (dB; higher is better). Bold and underline indicate the best and second-best results within each group.}
\label{tab:tandt_psnr}
\small
\setlength{\tabcolsep}{2pt}
\resizebox{\columnwidth}{!}{%
\begin{tabular}{c|l|ccccccc|c}
\toprule
& Method & Barn & Cat. & Church & Court. & Ign. & Meet. & Truck & Average \\
\midrule
\multirow{8}{*}{\rotatebox[origin=c]{90}{Offline}}
& COLMAP & \textbf{24.13} & \textbf{17.03} & 18.00 & 18.62 & \textbf{20.09} & 18.64 & 21.10 & 19.66 \\
& ACE0 & 16.62 & 16.87 & 17.22 & 15.33 & 19.56 & 18.31 & 20.55 & 17.78 \\
& ScaL3R & 20.13 & 14.86 & 15.36 & 18.19 & 16.65 & 17.28 & 18.20 & 17.24 \\
& VGGT-Long & 19.72 & 14.99 & 14.44 & 16.49 & 17.36 & 16.55 & 17.63 & 16.74 \\
& SAIL-Recon & 19.98 & 14.65 & 15.23 & 15.34 & 16.45 & 17.18 & 17.76 & 16.65 \\
& SAIL-Recon+BA & 23.50 & 16.41 & 16.86 & 17.80 & 19.61 & 19.35 & 21.27 & 19.26 \\
& Ours ($\Omega$) +BA & 23.96 & 16.89 & \underline{18.22} & \textbf{20.36} & \underline{19.97} & \textbf{19.65} & \textbf{21.47} & \textbf{20.07} \\
& Ours (DA3) +BA & \underline{23.97} & \underline{16.97} & \textbf{18.39} & \underline{20.35} & 19.88 & \underline{19.55} & \underline{21.33} & \underline{20.06} \\
\midrule
\multirow{4}{*}{\rotatebox[origin=c]{90}{Online}}
& VGGT-SLAM 2.0 & \underline{20.62} & 15.62 & 15.58 & 15.70 & 16.75 & 16.66 & 17.63 & 16.94 \\
& LingBotMap & 19.82 & 14.97 & 15.75 & 16.06 & 16.91 & 16.86 & 16.37 & 16.68 \\
& Ours ($\Omega$) & \textbf{20.83} & \textbf{15.73} & \underline{16.65} & \textbf{17.99} & \textbf{18.01} & \textbf{17.80} & \textbf{18.81} & \textbf{17.98} \\
& Ours (DA3) & 20.53 & \underline{15.65} & \textbf{16.75} & \underline{17.88} & \underline{17.69} & \underline{17.04} & \underline{18.56} & \underline{17.73} \\
\bottomrule
\end{tabular}%
}
\end{table}

%% file: tab/cam_tum.tex
\begin{table*}[t]
\centering
\caption{Camera pose ATE-RMSE on TUM RGB-D Handheld SLAM sequences (cm). Bold: best in each category. Underline: our method outperforms all competitors. Methods and results shown in gray use different evaluation settings and are excluded from best-result comparisons.}
\label{tab:cam_tum}
\scriptsize
\setlength{\tabcolsep}{1.5pt}
\resizebox{0.99\textwidth}{!}{%
\begin{tabular}{c|l|ccccccccc|c|cccc|c|c}
\toprule
 & Method & \multicolumn{10}{c|}{fr1} & \multicolumn{4}{c|}{fr2} & fr3 & Overall \\
 & & 360 & Desk & Desk2 & Floor & Plant & Room & RPY & Teddy & XYZ & Avg. & 360 & Desk & No-loop & Loop & Office & Avg. \\
\midrule
\multirow{5}{*}{\rotatebox[origin=c]{90}{Offline}}
 & Scal3R & 8.73 & 5.89 & 5.94 & 11.73 & 5.33 & 20.92 & 4.81 & 11.89 & 6.76 & 9.11 & 59.66 & 12.80 & 51.41 & 99.63 & 30.51 & 24.00 \\
 & SAIL-Recon & 8.00 & \textbf{2.19} & \textbf{3.19} & \textbf{9.68} & \textbf{3.53} & \textbf{11.50} & \textbf{2.27} & \textbf{4.72} & \textbf{1.07} & \textbf{5.13} & \textbf{50.74} & \textbf{3.43} & \textbf{51.00} & \textbf{22.57} & \textbf{4.31} & \textbf{12.73} \\
 & \textcolor{gray}{FastVGGT$^{1,2}$} & \textcolor{gray}{6.48} & \textcolor{gray}{2.18} & \textcolor{gray}{2.95} & \textcolor{gray}{13.01} & \textcolor{gray}{3.20} & \textcolor{gray}{10.97} & \textcolor{gray}{2.46} & \textcolor{gray}{3.57} & \textcolor{gray}{1.00} & \textcolor{gray}{5.09} & \textcolor{gray}{36.21} & \textcolor{gray}{2.81} & \textcolor{gray}{61.38} & \textcolor{gray}{19.01} & \textcolor{gray}{4.65} & \textcolor{gray}{12.13} \\
 & VGGT-Long & \textbf{6.32} & 6.11 & 5.99 & 11.13 & 6.15 & 16.91 & 3.74 & 12.47 & 5.34 & 8.24 & 63.50 & 23.78 & 95.30 & 82.30 & 63.46 & 28.75 \\
 & \textcolor{gray}{VGGT-Omega$^{1,2}$} & \textcolor{gray}{4.93} & \textcolor{gray}{1.92} & \textcolor{gray}{2.65} & \textcolor{gray}{2.58} & \textcolor{gray}{1.85} & \textcolor{gray}{5.40} & \textcolor{gray}{2.20} & \textcolor{gray}{2.64} & \textcolor{gray}{1.02} & \textcolor{gray}{2.80} & \textcolor{gray}{14.47} & \textcolor{gray}{1.25} & \textcolor{gray}{103.97} & \textcolor{gray}{29.96} & \textcolor{gray}{1.81} & \textcolor{gray}{12.62} \\
\midrule
\multirow{13}{*}{\rotatebox[origin=c]{90}{Online}}
 & Spann3R & 20.38 & 17.88 & 21.56 & 72.65 & 16.03 & 97.54 & 5.99 & 20.30 & 2.26 & 30.51 & -- & -- & -- & -- & -- & -- \\
 & \textcolor{gray}{CUT3R$^{2}$} & \textcolor{gray}{12.79} & \textcolor{gray}{4.61} & \textcolor{gray}{10.42} & \textcolor{gray}{10.95} & \textcolor{gray}{10.55} & \textcolor{gray}{22.89} & \textcolor{gray}{5.40} & \textcolor{gray}{11.34} & \textcolor{gray}{2.37} & \textcolor{gray}{10.15} & \textcolor{gray}{--} & \textcolor{gray}{--} & \textcolor{gray}{--} & \textcolor{gray}{--} & \textcolor{gray}{--} & \textcolor{gray}{--} \\
 & TTT3R & 18.02 & 31.93 & 19.72 & 58.62 & 24.62 & 65.61 & 5.51 & 42.29 & 8.82 & 30.57 & -- & -- & -- & -- & -- & -- \\
 & Stream3R & 20.02 & 60.96 & 80.30 & 69.41 & 27.97 & 95.27 & 5.23 & 29.63 & 2.33 & 43.46 & -- & -- & -- & -- & -- & -- \\
 & MASt3R-SLAM & 7.17 & 5.15 & 6.04 & 5.18 & 5.89 & 9.85 & 4.71 & 10.62 & 3.58 & 6.47 & 38.29 & 8.01 & 49.91 & 35.73 & 11.09 & 14.38 \\
 & \textcolor{gray}{SLAM-Former$^{3}$} & \textcolor{gray}{7.04} & \textcolor{gray}{1.98} & \textcolor{gray}{2.84} & \textcolor{gray}{8.06} & \textcolor{gray}{2.32} & \textcolor{gray}{9.85} & \textcolor{gray}{1.75} & \textcolor{gray}{3.05} & \textcolor{gray}{1.24} & \textcolor{gray}{4.24} & \textcolor{gray}{21.44} & \textcolor{gray}{2.59} & \textcolor{gray}{91.55} & \textcolor{gray}{29.05} & \textcolor{gray}{3.15} & \textcolor{gray}{13.28} \\
 & \textcolor{gray}{VGGT-SLAM$^{3}$} & \textcolor{gray}{8.69} & \textcolor{gray}{2.26} & \textcolor{gray}{3.00} & \textcolor{gray}{15.75} & \textcolor{gray}{2.33} & \textcolor{gray}{11.40} & \textcolor{gray}{2.94} & \textcolor{gray}{3.54} & \textcolor{gray}{1.87} & \textcolor{gray}{5.75} & \textcolor{gray}{66.59} & \textcolor{gray}{2.03} & \textcolor{gray}{49.64} & \textcolor{gray}{112.15} & \textcolor{gray}{28.25} & \textcolor{gray}{22.17} \\
 & VGGT-SLAM 2.0 & 6.66 & 2.28 & 3.03 & 4.54 & 3.12 & 5.38 & 2.30 & 9.30 & 1.21 & 4.20 & 10.68 & 3.11 & 58.87 & 11.25 & 5.80 & 9.11 \\
 & LingBotMap & 8.25 & 3.38 & 4.21 & 5.57 & 3.86 & 6.99 & 2.25 & 3.84 & 1.46 & 4.42 & 19.59 & 3.66 & \textbf{26.83} & 23.09 & 4.81 & 8.41 \\
 & AMB3R-VO (DA3) & \textbf{4.24} & \textbf{1.42} & 2.01 & 3.44 & 3.48 & 5.92 & 2.18 & 3.28 & 0.85 & 2.98 & 14.08 & 4.87 & 37.86 & 64.93 & 10.52 & 11.36 \\
 & SLAM3R & 18.49 & 4.38 & 52.62 & 20.90 & 13.87 & 52.35 & 5.00 & 19.17 & 4.36 & 21.24 & 93.44 & 18.96 & 89.52 & 126.71 & 14.92 & 38.19 \\
 & \textbf{Ours ($\Omega$)} & 4.44 & 2.01 & 2.81 & 2.41 & 1.81 & 4.07 & 2.02 & \underline{\textbf{2.88}} & 1.04 & 2.61 & 12.77 & \underline{\textbf{1.48}} & 45.64 & \underline{\textbf{6.93}} & \underline{\textbf{1.30}} & \underline{\textbf{6.54}} \\
 & \textbf{Ours (DA3)} & 4.27 & 1.53 & \underline{\textbf{1.94}} & \underline{\textbf{2.23}} & \underline{\textbf{1.56}} & \underline{\textbf{2.98}} & \underline{\textbf{1.74}} & 3.32 & \underline{\textbf{0.79}} & \underline{\textbf{2.26}} & \underline{\textbf{10.35}} & 1.81 & 53.00 & 9.29 & 1.34 & 6.87 \\
\bottomrule
\end{tabular}%
}
\par\smallskip
\parbox{0.94\textwidth}{\scriptsize
$^{1}$ Evaluated on an NVIDIA H200 GPU.
$^{2}$ Evaluated with subsampled input frames.
$^{3}$ Evaluated on keyframes output only.
}
\end{table*}

%% file: tab/cam_euroc.tex
\begin{table*}[t]
\centering
\caption{Camera pose ATE-RMSE on EuRoC (cm). Bold: best in each category. Underline: our method outperforms all competitors. Methods and results shown in gray use different evaluation settings and are excluded from best-result comparisons.}
\label{tab:cam_euroc}

\scriptsize
\setlength{\tabcolsep}{2pt}
\begin{tabular*}{0.97\textwidth}{@{\extracolsep{\fill}}c|l|ccccccccccc|c@{}}
\toprule
 & Method & MH01 & MH02 & MH03 & MH04 & MH05 & V101 & V102 & V103 & V201 & V202 & V203 & Average \\
\midrule
\multirow{5}{*}{\rotatebox[origin=c]{90}{Offline}}
 & Scal3R & 62.93 & 84.76 & 39.54 & 80.53 & 92.30 & 19.82 & 15.16 & 16.47 & 15.48 & 16.04 & 23.36 & \textbf{42.40} \\
 & SAIL-Recon & \textbf{16.12} & \textbf{27.20} & \textbf{24.07} & 245.24 & 235.24 & \textbf{8.38} & \textbf{12.88} & \textbf{13.83} & \textbf{13.88} & \textbf{8.10} & \textbf{10.26} & 55.93 \\
 & \textcolor{gray}{FastVGGT$^{1,2}$} & \textcolor{gray}{19.55} & \textcolor{gray}{24.52} & \textcolor{gray}{21.47} & \textcolor{gray}{187.41} & \textcolor{gray}{232.99} & \textcolor{gray}{6.69} & \textcolor{gray}{9.46} & \textcolor{gray}{11.68} & \textcolor{gray}{6.26} & \textcolor{gray}{6.83} & \textcolor{gray}{11.94} & \textcolor{gray}{48.98} \\
 & VGGT-Long & 57.32 & 88.35 & 47.50 & \textbf{75.98} & \textbf{70.88} & 15.90 & 27.69 & 38.39 & 17.16 & 15.71 & 28.37 & 43.93 \\
 & \textcolor{gray}{VGGT-Omega$^{1,2}$} & \textcolor{gray}{9.90} & \textcolor{gray}{10.70} & \textcolor{gray}{16.34} & \textcolor{gray}{13.92} & \textcolor{gray}{16.53} & \textcolor{gray}{4.20} & \textcolor{gray}{5.62} & \textcolor{gray}{6.69} & \textcolor{gray}{8.10} & \textcolor{gray}{4.76} & \textcolor{gray}{6.07} & \textcolor{gray}{9.35} \\
\midrule
\multirow{13}{*}{\rotatebox[origin=c]{90}{Online}}
 & Spann3R & 339.77 & 406.90 & 346.99 & 649.02 & 658.58 & 157.81 & 170.84 & 130.10 & 145.98 & 207.81 & 136.82 & 304.60 \\
 & \textcolor{gray}{CUT3R$^{2}$} & \textcolor{gray}{217.37} & \textcolor{gray}{191.22} & \textcolor{gray}{206.90} & \textcolor{gray}{148.30} & \textcolor{gray}{148.41} & \textcolor{gray}{64.84} & \textcolor{gray}{36.05} & \textcolor{gray}{91.50} & \textcolor{gray}{47.77} & \textcolor{gray}{31.46} & \textcolor{gray}{68.73} & \textcolor{gray}{113.87} \\
 & TTT3R & 419.66 & 437.87 & 253.77 & 481.79 & 349.43 & 109.78 & 101.44 & 115.90 & 93.96 & 77.08 & 92.40 & 230.28 \\
 & Stream3R & 410.02 & 442.94 & 302.63 & 650.14 & 672.70 & 157.40 & 138.64 & 148.65 & 148.80 & 159.93 & 141.04 & 306.63 \\
 & MASt3R-SLAM & 19.90 & 18.01 & 20.59 & 33.42 & 38.34 & 15.79 & 14.76 & 18.89 & 18.63 & 14.00 & 21.88 & 21.29 \\
 & \textcolor{gray}{SLAM-Former$^{3}$} & \textcolor{gray}{48.14} & \textcolor{gray}{85.78} & \textcolor{gray}{24.26} & \textcolor{gray}{44.23} & \textcolor{gray}{96.58} & \textcolor{gray}{9.66} & \textcolor{gray}{13.20} & \textcolor{gray}{16.47} & \textcolor{gray}{12.10} & \textcolor{gray}{10.77} & \textcolor{gray}{15.80} & \textcolor{gray}{34.27} \\
 & \textcolor{gray}{VGGT-SLAM$^{3}$} & \textcolor{gray}{55.08} & \textcolor{gray}{492.72} & \textcolor{gray}{64.07} & \textcolor{gray}{670.19} & \textcolor{gray}{116.92} & \textcolor{gray}{13.25} & \textcolor{gray}{17.58} & \textcolor{gray}{51.10} & \textcolor{gray}{26.60} & \textcolor{gray}{20.97} & \textcolor{gray}{192.92} & \textcolor{gray}{156.49} \\
 & VGGT-SLAM 2.0 & 12.89 & 14.62 & 10.95 & 20.74 & 35.95 & 6.62 & 6.37 & 6.80 & 5.53 & 6.00 & 10.75 & 12.47 \\
 & LingBotMap & 36.61 & 72.75 & 108.91 & 101.99 & 132.35 & 7.42 & 22.39 & 11.04 & 8.58 & 7.75 & 10.84 & 47.33 \\
 & AMB3R-VO (DA3) & 47.74 & 20.60 & 53.30 & 149.64 & 88.13 & 5.51 & 47.08 & 14.88 & 5.72 & 20.57 & 87.63 & 49.16 \\
 & SLAM3R & 299.60 & 237.94 & 239.68 & 214.04 & 410.64 & 35.16 & 104.79 & 156.72 & 166.87 & 54.19 & 170.61 & 190.02 \\
 & \textbf{Ours ($\Omega$)} & 11.46 & 8.57 & \underline{\textbf{10.56}} & \underline{\textbf{14.31}} & \underline{\textbf{21.68}} & \underline{\textbf{3.09}} & 4.90 & 5.79 & 3.89 & 5.01 & \underline{\textbf{6.26}} & 8.68 \\
 & \textbf{Ours (DA3)} & \underline{\textbf{4.40}} & \underline{\textbf{5.26}} & 12.14 & 14.34 & 25.62 & 3.68 & \underline{\textbf{2.96}} & \underline{\textbf{4.10}} & \underline{\textbf{3.79}} & \underline{\textbf{4.69}} & 6.43 & \underline{\textbf{7.95}} \\
\bottomrule
\end{tabular*}
\par\smallskip
\parbox{0.94\textwidth}{\scriptsize
$^{1}$ Evaluated on an NVIDIA H200 GPU.
$^{2}$ Evaluated with subsampled input frames.
$^{3}$ Evaluated on keyframes output only.}
\end{table*}

%% file: tab/pts_7s.tex
\begin{table*}[t]
\centering
\caption{Reconstruction accuracy and completeness on 7-Scenes (cm). Average results are computed over all test sequences. Bold: best in each category. Underline: our method outperforms all competitors. Methods and results shown in gray use different evaluation settings and are excluded from best-result comparisons.}
\label{tab:pts_7s}

\resizebox{0.94\textwidth}{!}{%
\begin{tabular}{c|l|ccccccc|c}
\toprule
 & Method & Chess & Fire & Heads & Office & Pumpkin & RedKitchen & Stairs & Average \\
 & & Acc. / Comp. & Acc. / Comp. & Acc. / Comp. & Acc. / Comp. & Acc. / Comp. & Acc. / Comp. & Acc. / Comp. & Acc. / Comp. \\
\midrule
\multirow{5}{*}{\rotatebox[origin=c]{90}{Offline}}
 & Scal3R & 2.42 / 5.85 & 2.62 / 2.69 & 2.27 / 3.29 & 5.34 / 5.26 & 5.95 / 3.97 & 3.47 / 4.46 & 2.65 / 19.97 & 3.79 / 6.20 \\
 & SAIL-Recon & \textbf{1.70} / 4.70 & \textbf{1.28} / \textbf{1.62} & \textbf{1.11} / \textbf{1.78} & \textbf{2.83} / \textbf{3.32} & \textbf{2.48} / \textbf{2.32} & \textbf{2.37} / \textbf{2.98} & \textbf{2.15} / \textbf{14.31} & \textbf{2.20} / \textbf{4.21} \\
 & \textcolor{gray}{FastVGGT$^{1}$} & \textcolor{gray}{2.39 / 1.78} & \textcolor{gray}{1.74 / 1.08} & \textcolor{gray}{1.59 / 0.97} & \textcolor{gray}{4.00 / 2.36} & \textcolor{gray}{6.26 / 1.91} & \textcolor{gray}{3.77 / 2.07} & \textcolor{gray}{3.08 / 9.92} & \textcolor{gray}{3.52 / 2.78} \\
 & VGGT-Long & 2.48 / \textbf{3.79} & 1.78 / 4.36 & 2.20 / 2.70 & 5.40 / 4.90 & 6.86 / 3.85 & 2.87 / 4.44 & 3.87 / 18.08 & 3.79 / 5.81 \\
 & \textcolor{gray}{VGGT-Omega$^{1}$} & \textcolor{gray}{2.30 / 1.68} & \textcolor{gray}{1.44 / 1.07} & \textcolor{gray}{1.15 / 0.86} & \textcolor{gray}{2.93 / 2.12} & \textcolor{gray}{3.10 / 1.78} & \textcolor{gray}{3.37 / 2.14} & \textcolor{gray}{3.16 / 11.82} & \textcolor{gray}{2.76 / 2.93} \\
\midrule
\multirow{13}{*}{\rotatebox[origin=c]{90}{Online}}
& \textcolor{gray}{Spann3R$^{2}$} & \textcolor{gray}{3.40 / 2.16} & \textcolor{gray}{1.80 / 1.24} & \textcolor{gray}{2.34 / 1.42} & \textcolor{gray}{5.14 / 3.45} & \textcolor{gray}{3.60 / 2.31} & \textcolor{gray}{5.08 / 2.81} & \textcolor{gray}{4.26 / 9.39} & \textcolor{gray}{4.13 / 3.30} \\
& \textcolor{gray}{CUT3R$^{2}$} & \textcolor{gray}{10.71 / 51.44} & \textcolor{gray}{2.91 / 1.45} & \textcolor{gray}{2.43 / 1.61} & \textcolor{gray}{6.30 / 4.50} & \textcolor{gray}{3.56 / 1.89} & \textcolor{gray}{3.54 / 2.42} & \textcolor{gray}{4.30 / 12.58} & \textcolor{gray}{4.91 / 9.24} \\
& \textcolor{gray}{TTT3R$^{2}$} & \textcolor{gray}{3.61 / 2.86} & \textcolor{gray}{2.29 / 1.51} & \textcolor{gray}{2.17 / 1.39} & \textcolor{gray}{5.87 / 3.94} & \textcolor{gray}{3.04 / 2.05} & \textcolor{gray}{4.06 / 2.75} & \textcolor{gray}{3.07 / 22.21} & \textcolor{gray}{3.89 / 4.90} \\
 & Stream3R & 3.06 / 2.05 & 1.83 / 1.26 & 2.59 / 2.69 & 8.86 / 14.83 & 3.80 / 2.16 & 5.71 / 2.32 & 4.97 / 15.19 & 5.22 / 6.39 \\
 & MASt3R-SLAM & 4.09 / 1.98 & 2.52 / 1.28 & 2.60 / 1.23 & 3.79 / 2.24 & 3.74 / 1.75 & 3.98 / 2.11 & 4.02 / 14.24 & 3.69 / 3.29 \\
 & \textcolor{gray}{SLAM-Former$^{3}$} & \textcolor{gray}{1.55 / 2.01} & \textcolor{gray}{1.12 / 1.59} & \textcolor{gray}{0.82 / 1.28} & \textcolor{gray}{2.62 / 2.74} & \textcolor{gray}{1.83 / 2.34} & \textcolor{gray}{2.43 / 3.23} & \textcolor{gray}{2.55 / 4.76} & \textcolor{gray}{2.09 / 2.77} \\
 & \textcolor{gray}{VGGT-SLAM$^{3}$} & \textcolor{gray}{2.05 / 3.05} & \textcolor{gray}{1.26 / 3.76} & \textcolor{gray}{1.86 / 1.38} & \textcolor{gray}{5.02 / 4.06} & \textcolor{gray}{7.23 / 2.53} & \textcolor{gray}{2.45 / 3.45} & \textcolor{gray}{3.81 / 12.80} & \textcolor{gray}{3.49 / 4.40} \\
 & VGGT-SLAM 2.0 & 2.63 / 3.04 & 2.08 / 3.33 & 1.86 / 2.44 & 3.21 / 5.15 & 2.83 / 6.88 & 3.12 / 3.19 & \textbf{2.35} / 18.41 & 2.78 / 5.68 \\
 & LingBotMap & 3.16 / 2.28 & 2.70 / 1.38 & 1.96 / 1.17 & 3.75 / 2.26 & 3.46 / 1.54 & 3.41 / 2.15 & 4.18 / 18.01 & 3.39 / 3.74 \\
 & AMB3R-VO (DA3) & 2.90 / 2.19 & 1.83 / 1.29 & 1.88 / 1.27 & 3.72 / 2.95 & 2.52 / 1.89 & 3.06 / 2.32 & 3.39 / 7.94 & 2.96 / 2.85 \\
 & SLAM3R & 2.99 / 1.66 & 1.76 / 1.11 & 1.73 / 1.08 & 3.72 / 2.64 & 2.45 / 1.70 & 3.10 / 2.18 & 4.43 / 8.55 & 3.08 / 2.70 \\
 & \textbf{Ours ($\Omega$)} & 2.61 / 1.39 & 2.02 / 1.12 & 1.47 / 0.78 & 3.01 / 1.87 & 2.46 / 1.34 & 2.88 / 1.80 & 3.51 / 8.97 & 2.73 / 2.38 \\
 & \textbf{Ours (DA3)} & \textbf{2.24} / \underline{\textbf{1.31}} & \textbf{1.68} / \underline{\textbf{0.98}} & \textbf{1.34} / \underline{\textbf{0.74}} & \underline{\textbf{2.64}} / \underline{\textbf{1.65}} & \underline{\textbf{2.02}} / \underline{\textbf{1.25}} & \textbf{2.50} / \underline{\textbf{1.73}} & 2.62 / \underline{\textbf{5.36}} & \textbf{2.30} / \underline{\textbf{1.88}} \\
\bottomrule
\end{tabular}%
}
\par\smallskip
\parbox{0.94\textwidth}{\scriptsize
$^{1}$ Evaluated on an NVIDIA H200 GPU.
$^{2}$ Evaluated with subsampled input frames.
$^{3}$ Evaluated on keyframes output only.
}
\end{table*}

%% file: tab/pts_euroc.tex
\begin{table*}[t]
\centering
\caption{Reconstruction accuracy and completeness on EuRoC Vicon Room (cm). Bold: best in each category. Underline: our method outperforms all competitors. Methods and results shown in gray use different evaluation settings and are excluded from best-result comparisons.}
\label{tab:pts_euroc}

\resizebox{0.94\textwidth}{!}{%
\begin{tabular}{c|l|cccccc|c}
\toprule
 & Method & V101 & V102 & V103 & V201 & V202 & V203 & Average \\
 & & Acc. / Comp. & Acc. / Comp. & Acc. / Comp. & Acc. / Comp. & Acc. / Comp. & Acc. / Comp. & Acc. / Comp. \\
\midrule
\multirow{5}{*}{\rotatebox[origin=c]{90}{Offline}}
 & Scal3R & 11.35 / 22.27 & 6.43 / 7.71 & 10.73 / 13.58 & 5.64 / 15.97 & 7.85 / 15.68 & 14.97 / 8.34 & 9.49 / 13.92 \\
 & SAIL-Recon & \textbf{3.20} / \textbf{15.68} & \textbf{4.59} / \textbf{6.96} & \textbf{5.24} / \textbf{8.94} & \textbf{4.38} / \textbf{13.79} & \textbf{4.70} / \textbf{11.87} & \textbf{5.86} / 8.50 & \textbf{4.66} / \textbf{10.96} \\
 & \textcolor{gray}{FastVGGT$^{1,2}$} & \textcolor{gray}{4.23 / 6.00} & \textcolor{gray}{4.83 / 4.71} & \textcolor{gray}{5.15 / 5.99} & \textcolor{gray}{5.55 / 7.03} & \textcolor{gray}{6.78 / 7.97} & \textcolor{gray}{6.83 / 6.30} & \textcolor{gray}{5.56 / 6.33} \\
 & VGGT-Long & 8.51 / 24.08 & 18.97 / 13.61 & 34.78 / 28.71 & 5.45 / 17.91 & 8.69 / 16.84 & 11.17 / \textbf{8.11} & 14.60 / 18.21 \\
 & \textcolor{gray}{VGGT-Omega$^{1,2}$} & \textcolor{gray}{2.84 / 4.47} & \textcolor{gray}{3.87 / 3.90} & \textcolor{gray}{4.30 / 5.20} & \textcolor{gray}{5.04 / 6.13} & \textcolor{gray}{4.39 / 6.38} & \textcolor{gray}{4.22 / 4.85} & \textcolor{gray}{4.11 / 5.15} \\
\midrule
\multirow{13}{*}{\rotatebox[origin=c]{90}{Online}}
 & Spann3R & 39.94 / 149.41 & 29.11 / 179.43 & 49.09 / 69.80 & 28.36 / 60.58 & 11.90 / 308.59 & 34.39 / 47.57 & 32.13 / 135.90 \\
 & \textcolor{gray}{CUT3R$^{2}$} & \textcolor{gray}{29.73 / 18.72} & \textcolor{gray}{19.35 / 10.88} & \textcolor{gray}{45.82 / 36.33} & \textcolor{gray}{27.35 / 25.37} & \textcolor{gray}{19.77 / 11.67} & \textcolor{gray}{21.57 / 12.21} & \textcolor{gray}{27.26 / 19.20} \\
 & TTT3R & 36.02 / 20.25 & 31.59 / 11.55 & 46.32 / 86.54 & 40.69 / 12.35 & 39.19 / 18.45 & 41.30 / 15.45 & 39.18 / 27.43 \\
 & Stream3R & 55.63 / 60.04 & 52.63 / 44.26 & 29.02 / 195.13 & 28.69 / 20.52 & 45.53 / 42.75 & 43.53 / 40.03 & 42.50 / 67.12 \\
 & MASt3R-SLAM & 5.17 / 14.27 & 5.22 / 5.49 & 7.42 / 10.95 & 7.65 / 10.27 & 7.51 / 9.29 & 6.73 / 8.82 & 6.62 / 9.85 \\
 & \textcolor{gray}{SLAM-Former$^{3}$} & \textcolor{gray}{3.72 / 18.18} & \textcolor{gray}{5.20 / 6.15} & \textcolor{gray}{9.78 / 13.36} & \textcolor{gray}{4.70 / 9.47} & \textcolor{gray}{5.03 / 14.42} & \textcolor{gray}{7.69 / 8.96} & \textcolor{gray}{6.02 / 11.76} \\
 & \textcolor{gray}{VGGT-SLAM$^{3}$} & \textcolor{gray}{9.00 / 13.34} & \textcolor{gray}{12.33 / 7.59} & \textcolor{gray}{71.46 / 90.27} & \textcolor{gray}{24.09 / 28.34} & \textcolor{gray}{22.14 / 18.09} & \textcolor{gray}{98.59 / 146.76} & \textcolor{gray}{39.60 / 50.73} \\
 & VGGT-SLAM 2.0 & 5.15 / 10.52 & 7.47 / 12.07 & 5.27 / 12.58 & 5.38 / 10.91 & 6.86 / 12.97 & 10.36 / 12.10 & 6.75 / 11.86 \\
 & LingBotMap & 6.72 / 6.76 & 11.91 / 6.06 & 8.10 / 6.13 & 6.35 / 6.02 & 8.40 / 7.32 & 7.41 / 5.63 & 8.15 / 6.32 \\
 & AMB3R-VO (DA3) & 6.41 / 8.57 & 25.37 / 13.81 & 9.84 / 10.12 & 4.97 / 8.17 & 12.89 / 8.60 & 50.56 / 20.65 & 18.34 / 11.65 \\
 & SLAM3R & 13.02 / 18.08 & 26.79 / 148.14 & 60.38 / 303.79 & 29.24 / 66.39 & 16.37 / 22.05 & 31.82 / 277.20 & 29.60 / 139.28 \\
 & \textbf{Ours ($\Omega$)} & \textbf{3.56} / \underline{\textbf{4.49}} & 4.31 / 4.27 & 4.67 / 5.21 & 4.27 / 5.12 & 6.85 / 6.34 & 6.31 / 5.11 & 5.00 / 5.09 \\
 & \textbf{Ours (DA3)} & 4.06 / 4.56 & \underline{\textbf{3.93}} / \underline{\textbf{3.67}} & \underline{\textbf{4.20}} / \underline{\textbf{4.80}} & \underline{\textbf{4.22}} / \underline{\textbf{4.98}} & \textbf{6.82} / \underline{\textbf{6.29}} & \textbf{5.88} / \underline{\textbf{4.74}} & \textbf{4.85} / \underline{\textbf{4.84}} \\
\bottomrule
\end{tabular}%
}
\par\smallskip
\parbox{0.94\textwidth}{\scriptsize
$^{1}$ Evaluated on an NVIDIA H200 GPU.
$^{2}$ Evaluated with subsampled input frames.
$^{3}$ Evaluated on keyframes output only.
}
\end{table*}

%% file: tab/pts_tandt.tex
\begin{table*}[t]
\centering
\caption{Reconstruction accuracy and completeness on Tanks and Temples (cm). Bold: best in each category. Underline: our method outperforms all competitors. Methods and results shown in gray use different evaluation settings and are excluded from best-result comparisons.}
\label{tab:pts_tandt}

\resizebox{0.94\textwidth}{!}{%
\begin{tabular}{c|l|ccccccc|c}
\toprule
 & Method & Barn & Caterpillar & Church & Courthouse & Ignatius & Meetingroom & Truck & Average \\
 & & Acc. / Comp. & Acc. / Comp. & Acc. / Comp. & Acc. / Comp. & Acc. / Comp. & Acc. / Comp. & Acc. / Comp. & Acc. / Comp. \\
\midrule
\multirow{5}{*}{\rotatebox[origin=c]{90}{Offline}}
 & Scal3R & 9.29 / 6.84 & 10.27 / \textbf{2.57} & 48.14 / 49.13 & \textbf{20.31} / \textbf{18.27} & 3.22 / 1.16 & \textbf{6.40} / \textbf{10.08} & \textbf{2.59} / \textbf{2.08} & \textbf{14.32} / 12.88 \\
 & SAIL-Recon & \textbf{9.27} / 11.27 & 12.10 / 3.34 & \textbf{30.05} / \textbf{32.01} & 60.99 / 40.19 & 5.60 / 1.60 & 6.83 / 14.29 & 4.91 / 3.06 & 18.54 / 15.11 \\
 & \textcolor{gray}{FastVGGT$^{1}$} & \textcolor{gray}{11.98 / 8.06} & \textcolor{gray}{9.50 / 4.09} & \textcolor{gray}{25.12 / 58.87} & \textcolor{gray}{41.56 / 39.32} & \textcolor{gray}{4.00 / 2.68} & \textcolor{gray}{10.41 / 14.18} & \textcolor{gray}{5.65 / 3.44} & \textcolor{gray}{15.46 / 18.66} \\
 & VGGT-Long & 11.85 / \textbf{5.86} & \textbf{10.19} / 3.02 & 88.04 / 35.91 & 29.11 / 21.84 & \textbf{2.39} / \textbf{1.11} & 7.74 / 10.30 & 2.73 / 3.36 & 21.72 / \textbf{11.63} \\
 & \textcolor{gray}{VGGT-Omega$^{1}$} & \textcolor{gray}{7.62 / 5.33} & \textcolor{gray}{8.62 / 2.34} & \textcolor{gray}{15.69 / 18.77} & \textcolor{gray}{25.89 / 15.49} & \textcolor{gray}{1.71 / 0.96} & \textcolor{gray}{8.24 / 8.62} & \textcolor{gray}{3.03 / 1.87} & \textcolor{gray}{10.12 / 7.63} \\
\midrule
\multirow{9}{*}{\rotatebox[origin=c]{90}{Online}}
 & MASt3R-SLAM & \textbf{7.13} / 5.90 & 9.12 / 2.31 & 42.71 / 35.30 & 91.37 / 72.51 & \textbf{1.75} / \textbf{0.96} & 11.84 / 9.38 & 3.56 / 2.14 & 23.93 / 18.36 \\
 & \textcolor{gray}{SLAM-Former$^{3}$} & \textcolor{gray}{11.47 / 6.44} & \textcolor{gray}{11.16 / 3.09} & \textcolor{gray}{28.79 / 37.16} & \textcolor{gray}{135.50 / 47.40} & \textcolor{gray}{3.08 / 1.37} & \textcolor{gray}{8.89 / 8.28} & \textcolor{gray}{5.03 / 2.42} & \textcolor{gray}{29.13 / 15.17} \\
 & \textcolor{gray}{VGGT-SLAM$^{3}$} & \textcolor{gray}{15.64 / 7.26} & \textcolor{gray}{9.85 / 2.38} & \textcolor{gray}{51.33 / 27.78} & \textcolor{gray}{94.69 / 47.71} & \textcolor{gray}{2.61 / 1.13} & \textcolor{gray}{12.49 / 9.32} & \textcolor{gray}{3.10 / 1.83} & \textcolor{gray}{27.10 / 13.92} \\
 & VGGT-SLAM 2.0 & 7.28 / \textbf{4.89} & \textbf{9.10} / \textbf{2.21} & 36.51 / 30.82 & 53.81 / 23.40 & 2.41 / 1.03 & \textbf{8.68} / 8.22 & \textbf{3.32} / 1.89 & 17.30 / 10.35 \\
 & LingBotMap & 15.10 / 6.29 & 13.06 / 3.01 & 29.66 / 22.64 & 54.20 / 21.64 & 4.54 / 1.37 & 11.98 / 8.77 & 8.44 / 2.61 & 19.57 / 9.48 \\
 & AMB3R-VO (DA3) & 93.78 / 21.45 & 11.49 / 3.10 & 29.80 / 42.03 & 40.93 / 27.08 & 3.32 / 1.11 & 18.74 / 15.30 & 3.68 / 2.25 & 28.82 / 16.05 \\
 & SLAM3R & 13.17 / 227.92 & 12.73 / 6.95 & 57.49 / 148.57 & 119.40 / 576.42 & 3.09 / 1.08 & 14.57 / 35.55 & 5.49 / 4.87 & 32.28 / 143.05 \\
 & \textbf{Ours ($\Omega$)} & 11.93 / 5.71 & 10.02 / 2.26 & 21.57 / 17.96 & \textbf{30.32} / \underline{\textbf{16.05}} & 3.32 / 1.17 & 9.11 / 7.86 & 3.90 / 1.85 & 12.88 / \underline{\textbf{7.55}} \\
 & \textbf{Ours (DA3)} & 9.40 / 5.14 & 10.55 / 2.24 & \underline{\textbf{17.37}} / \underline{\textbf{17.36}} & 33.48 / 17.95 & 3.23 / 1.08 & 9.47 / \underline{\textbf{7.23}} & 3.53 / \underline{\textbf{1.83}} & \underline{\textbf{12.43}} / \underline{\textbf{7.55}} \\
\bottomrule
\end{tabular}%
}
\par\smallskip
\parbox{0.94\textwidth}{\scriptsize
$^{1}$ Evaluated on an NVIDIA H200 GPU.
$^{2}$ Evaluated with subsampled input frames.
$^{3}$ Evaluated on keyframes output only.

}
\end{table*}